\documentclass[letterpaper,journal]{IEEEtran}
\usepackage{amsmath,amsfonts}
\usepackage{algorithmic}
\usepackage{algorithm}
\usepackage{array}
\usepackage[caption=false,font=normalsize,labelfont=sf,textfont=sf]{subfig}
\usepackage{textcomp}
\usepackage{stfloats}
\usepackage{url}
\usepackage{verbatim}
\usepackage{graphicx}
\usepackage{cite}
\usepackage{booktabs}
\usepackage[table]{xcolor}
\usepackage[hidelinks]{hyperref}
\definecolor{mygrey}{RGB}{220,220,220}
\definecolor{mycolor}{HTML}{a7caea} 
 
\definecolor{mygreen}{HTML}{95BAA6}
\definecolor{myblue}{HTML}{4b8dbc}
\definecolor{myyellow}{HTML}{E2CD89}

\usepackage{pifont}
\newcommand{\red}[1]{\textcolor{red}{#1}}

\usepackage{multirow}
\usepackage{makecell}
\usepackage[normalem]{ulem}
\begin{document}

\title{Fast-SAM3Dv2: 3Dfy Anything in Images Faster with High-Fidelity Reconstruction}

\author{Mingqiang Wu, Chuanguang Yang, Weilun Feng, Zhiliang Chen, Yuqi Li, Guoxin Fan, Jitao Lu, Zhulin An, Libo Huang, Boyu Diao, Fei Wang, Yingli Tian, ~\IEEEmembership{Fellow,~IEEE,} Tingwen Huang,~\IEEEmembership{Fellow,~IEEE,} Yongjun Xu
\thanks{M. Wu, W. Feng, G. Fan, and J. Lu are with the State Key Laboratory of AI Safety, Institute of Computing Technology, Chinese Academy of Sciences, Beijing, China, and also with University of Chinese Academy of Sciences, Beijing, China (e-mail: wumingqiang25e@ict.ac.cn).}
\thanks{C. Yang, Z. An, L. Huang, F. Wang and B. Diao are with the State Key Laboratory of AI Safety, Institute of Computing Technology, Chinese Academy of Sciences (e-mail: yangchuanguang@ict.ac.cn).}
\thanks{Z. Chen is with the China University of Mining and Technology (Beijing), Beijing, China.}
\thanks{Y. Xu is with the State Key Laboratory of AI Safety, Institute of Computing Technology, Chinese Academy of Sciences and also with Xiamen Institute of Data Intelligence, Xiamen, China.}
\thanks{T. Huang is with the School of Computer Science and Control Engineering, Shenzhen University of Advanced Technology.}
\thanks{Y. Li and Y. Tian are with the Department of Electrical Engineering, The City College, and the Department of Computer Science, the Graduate Center, the City University of New York.}
\thanks{Corresponding author: Chuanguang Yang.}
}

\maketitle

\begin{abstract}

Modern image-to-3D generation models enable scalable open-world 3D asset creation from complex visual inputs, but their deployment remains challenging due to the high computational costs of iterative generation and high-dimensional 3D refinement. Existing acceleration methods exploit feature redundancy while overlooking structural evolution, extrapolation uncertainty, and spatially non-uniform computation requirements, which can compromise reconstruction quality. To address these limitations, we propose \textit{Fast-SAM3Dv2}, a training-free acceleration framework for fast and high-fidelity end-to-end image-to-3D generation. Fast-SAM3Dv2 coordinates computation scheduling, cache prediction, and attention allocation through three complementary mechanisms: (1) \textit{Temporal-Structural Sensitivity-Aware Cache (TS-Cache)}, which jointly considers temporal dynamics, feature variations, and occupancy-based structural feedback to determine when to perform full computation or reuse cached states. (2) \textit{Evolution-Risk-Aware Damped Extrapolation (ERDE)}, which estimates evolution risk from trajectory variation, curvature, and prediction horizon to assess extrapolation reliability and adaptively damp predicted increments, mitigating prediction drift and error accumulation. (3) \textit{Spectral-Rank Block-Sparse Attention (SRB-Attn)}, which uses spectral priors extracted from coarse 3D structures to rank spatial blocks and guide probabilistic global attention routing while preserving local interactions. Extensive experiments on SAM3D demonstrate that Fast-SAM3Dv2 achieves up to $3.08\times$ inference speedup while maintaining high-fidelity reconstruction and accurate spatial layouts. Further experiments on models sharing the same architectural paradigm demonstrate consistent gains in efficiency and reconstruction quality, supporting broader applicability.We will release the code at \textcolor[HTML]{005BCC}{\url{https://github.com/wlfeng0509/Fast-SAM3D}}.

\end{abstract}

\begin{IEEEkeywords}
3D generation, diffusion models, inference Acceleration, feature caching, sparse attention
\end{IEEEkeywords}

\section{Introduction}
\label{sec:intro}

Recent advances in large-scale image-to-3D generation models\cite{sam3d,trellis,trellis-s2} have enabled scalable open-world 3D asset creation from complex visual inputs, providing a foundation for content creation, simulation, and embodied applications. 
Unlike traditional 3D reconstruction pipelines \cite{wu2024direct3d,wu2025direct3d,mildenhall2021nerf,wang2024dust3r,yang2025fast3r}, that rely on category-specific priors, per-instance optimization, or costly post-processing, modern end-to-end frameworks directly generate structured 3D representations through iterative refinement. 
Among them, SAM3D\cite{sam3d,mvsam3d} represents a significant step toward open-world 3D generation by leveraging image conditions and instance-level guidance to recover object geometry, appearance, and spatial structures. However, such powerful generation capabilities incur substantial computational costs due to iterative denoising, long sparse 3D token sequences, and high-dimensional geometric refinement, resulting in prohibitive inference latency for practical deployment.

To reduce the prohibitive inference cost, recent training-free acceleration methods\cite{song2020ddim,lu2025dpm} have explored various forms of computation reduction, including denoising step skipping, feature caching\cite{teacache,taylorseer}, and sparse token computation \cite{zou2024toca,chen2025flash3d,wu2026echo}. These approaches have achieved promising acceleration by exploiting temporal redundancy, feature similarity, or spatial sparsity in generative models. However, directly applying such strategies to end-to-end 3D generation remains unreliable. The underlying reason is that existing methods generally assume that redundant computation can be safely removed based on local similarity or static importance estimation, while overlooking how computation reduction interacts with the evolving geometric structures during 3D refinement.

In this work, we reveal that accelerating end-to-end 3D generation introduces overlooked \textbf{structure-sensitive acceleration risks}. The geometric consequences of computation reduction depend on the evolving generation state: the same acceleration decision may introduce negligible errors at one stage but cause substantial structural degradation at another. Such differences arise from the mismatch\cite{chung2026seacache} between feature and structural changes, the evolving generation trajectory, and the non-uniform distribution of structural complexity. Therefore, effective acceleration requires understanding how these structural sensitivities affect computation reduction and adapting acceleration decisions accordingly.

Specifically, we identify three major manifestations of structure-sensitive acceleration risks in end-to-end 3D generation.
First, \textit{inconsistency risk} arises because variations in latent features do not consistently reflect changes in decoded 3D structures\cite{sam3d}. Consequently, feature-only cache scheduling~\cite{teacache,speca,ma2024deepcache} may reuse cached states when structural changes still require full computation.
Second, \textit{trajectory evolution risk} arises because historical evolution trends may become unreliable as generation progresses. Changes in trajectory direction and curvature, together with longer extrapolation intervals, can cause cache extrapolation~\cite{taylorseer,hicache,dicache} to deviate from the underlying generation trajectory.
Third, \textit{complexity risk} stems from the highly non-uniform structural complexity across spatial regions. Spatial computation reduction~\cite{feng2026fast,zou2024toca,zou2024duca} can compromise critical structures when the allocation of interactions does not match their refinement requirements.
These observations motivate acceleration strategies that adapt computation scheduling, trajectory extrapolation, and spatial interaction allocation to the structural sensitivities of 3D generation.

To address these challenges, we propose \textbf{Fast-SAM3Dv2}, a training-free acceleration framework for fast and high-fidelity end-to-end image-to-3D generation. Guided by the identified structure-sensitive acceleration risks, Fast-SAM3Dv2 adapts computation scheduling, cache extrapolation, and spatial attention allocation to the evolving generation process. The framework integrates three complementary mechanisms, described below, to reduce inference costs while preserving geometric fidelity and spatial layout.

\noindent\textbf{(1) Temporal-Structural Sensitivity-Aware Cache (TS-Cache).}
Existing cache scheduling methods\cite{ma2024deepcache,teacache,speca} typically rely on instantaneous feature variations to determine skipped steps, which cannot reliably reflect geometric stability during 3D refinement.
TS-Cache jointly models temporal evolution, feature variation, and structural stability, estimating computation skipping risks through dynamic error thresholds and occupancy-based structural feedback to adaptively determine critical moments requiring full computation.

\noindent\textbf{(2) Evolution-Risk-Aware Damped Extrapolation (ERDE).}
Existing cache prediction methods\cite{taylorseer,hicache,dicache} typically extrapolate skipped states from previously computed steps, which may accumulate structural deviations when the evolution direction changes or the prediction interval becomes long.
ERDE introduces an evolution-risk-aware extrapolation strategy that estimates prediction reliability from trajectory variation, curvature, and temporal distance, and adaptively adjusts extrapolated increments through damping factors to improve cache prediction robustness while maintaining the original computation schedule.

\noindent\textbf{(3) Spectral-Rank Block-Sparse Attention (SRB-Attn).}
SRB-Attn addresses redundant attention computation\cite{chen2025flash3d,wu2024ptv3} during fine-grained 3D refinement by introducing a structure-aware sparse attention strategy. It exploits spectral priors from intermediate 3D structures to characterize regional geometric complexity and performs spectral-guided block routing to allocate intensive global attention toward high-complexity regions while reducing unnecessary interactions in simple regions. This design preserves local spatial continuity and reduces attention redundancy without altering the original token representation.

The contributions of this work are summarized as follows:
\begin{itemize}
    \item We identify three overlooked structure-sensitive acceleration risks in end-to-end 3D generation, including inconsistency risk, trajectory evolution risk, and complexity risk. These findings reveal why redundancy-based computation reduction can compromise geometric fidelity.

    \item We propose \textbf{Fast-SAM3Dv2}, a training-free acceleration framework that adapts computation scheduling, cache extrapolation, and spatial attention allocation to the structural sensitivities of end-to-end image-to-3D generation.

    \item We develop three complementary mechanisms. TS-Cache uses temporal dynamics, feature variations, and structural feedback to schedule full computation and cache reuse. ERDE estimates evolution risk to assess extrapolation reliability and adaptively damp predicted increments. SRB-Attn uses spectral priors to guide block-level sparse attention routing.

    \item We conduct extensive experiments on SAM3D, MV-SAM3D, TRELLIS, and TRELLIS.2, demonstrating improved inference efficiency over existing training-free acceleration methods while preserving geometric fidelity and spatial layout where applicable.
\end{itemize}

This journal manuscript substantially extends our preliminary conference version, Fast-SAM3D~\cite{feng2026fast}, in both methodology and evaluation. While the conference version focuses on stage-specific redundancy reduction, Fast-SAM3Dv2 further examines how computation reduction interacts with structural changes, trajectory evolution, and spatial complexity, and develops acceleration strategies that account for these effects. We broaden the evaluation to shared paradigm models and both single-view and multi-view reconstruction settings, with additional comparison methods and more comprehensive analyses of reconstruction quality, computational efficiency, and component behavior.

\section{Related Works}

\subsection{3D Reconstruction and Generation.}
Recent advances in 3D reconstruction\cite{3dsurvey,wang2024dust3r,yang2025fast3r} have evolved from recovering predefined geometric representations, including voxels\cite{zhou2018voxelnet,choy20163d}, point clouds\cite{qi2017pointnet,wang2025vggt,Benchmark}, and meshes\cite{worchel2022multi}, toward scalable generation of structured 3D assets.
Neural implicit representations based on signed distance fields and neural radiance fields\cite{park2019deepsdf,mildenhall2021nerf,barron2021mip} further improve the modeling of continuous geometry and appearance.
With the emergence of large-scale generative models, recent approaches increasingly adopt end-to-end generation paradigms, where diffusion models and transformer-based architectures \cite{vaswani2017attention} directly map visual conditions to 3D representations.
Image-to-3D generation frameworks\cite{hong2024lrm,wu2024direct3d,wu2025direct3d} learn image-to-3D mappings, while structured latent generation approaches\cite{trellis,trellis-s2} exploit sparse 3D representations to enhance geometric fidelity and appearance modeling.
More recent open-world reconstruction paradigms\cite{hunyuan3d2025hunyuan3d,sam3d} further incorporate strong visual priors and object-level conditions to generate complex 3D assets from single images.
However, these models typically rely on iterative refinement over large latent spaces, resulting in substantial inference costs and motivating efficient generation techniques.

\subsection{Efficient Generative Model Inference.}
Sampling-based approaches reduce the inference cost of diffusion models\cite{ho2020ddpm,song2020ddim} by decreasing iterative denoising steps through accelerated sampling methods\cite{song2020ddim,lu2022dpm,lu2025dpm}.
Knowledge distillation improves model efficiency in visual recognition\cite{yang2023online} and generation\cite{salimans2022progressivedistill,song2023consistency}, while quantization approaches\cite{shang2023ptq4dm,li2023qdiffusion,feng2026mpq} reduce computation and memory costs through low-bit representations.
Recent training-free methods exploit inference redundancy through feature caching, trajectory prediction, token reduction, and sparse attention.
Caching approaches\cite{dicache,hicache,taylorseer,speca,teacache,easycache} reduce repeated computation by reusing intermediate features or predicting future states.
Token reduction methods\cite{dynamicvit,bolya2022token,bolya2023token} reduce sequence length by pruning or aggregating redundant tokens, while sparse attention approaches\cite{chen2025flash3d,zhang2025fastSTA,child2019generating,feng2025quantsparse} reduce unnecessary token interactions by restricting attention connectivity.
However, existing methods mainly rely on temporal similarity, feature consistency, or predefined sparsity patterns, without explicitly modeling the reliability of cached trajectories and the dynamic evolution of generated structures.

\subsection{Efficient 3D Generation.}
Efficient 3D generation faces challenges from sparse spatial representations, long token sequences, and geometry-sensitive refinement.
For volumetric representations, existing methods~\cite{feng2024potamoi,woollard2025instamap,fridovich2022plenoxels} accelerate rendering or optimization through spatial coherence and compact representations.
Optimization-based approaches~\cite{ren2026fastgs,chen2025dashgaussian} further reduce per-scene fitting costs through efficient densification and pruning.
Methods for efficient 3D reconstruction, generation, and understanding exploit quantization~\cite{feng2025qvggt}, token optimization~\cite{shen2025fastvggt,huang2025fast3d}, caching~\cite{yang2025fast3dcache}, and stage-aware acceleration~\cite{feng2026fast}.
For efficient 3D attention, PTv3~\cite{wu2024ptv3} uses serialized local groups, while Flash3D~\cite{chen2025flash3d} combines spatial hashing with hardware-aligned bucket attention.
These attention designs exploit geometric locality to reduce interaction costs while supporting information exchange across spatial groups.
However, these approaches do not jointly account for feature-structure inconsistency, trajectory evolution, and spatial complexity when allocating computation during 3D generation.

\begin{figure*}[t]
    \centering
    \includegraphics[width=1.0\linewidth]{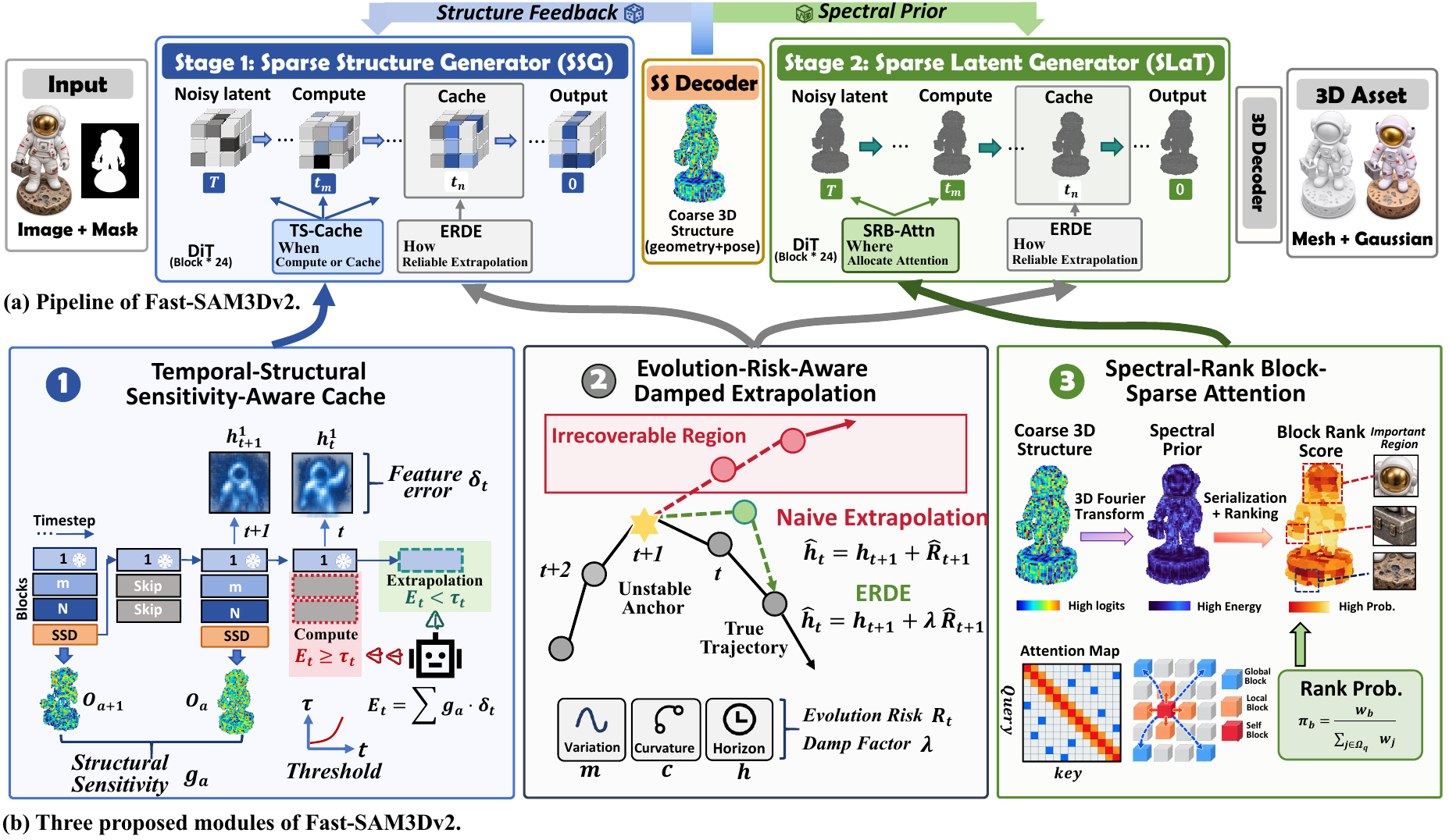}
\caption{\textbf{Overview of Fast-SAM3Dv2.}
(a) The Fast-SAM3Dv2 pipeline connects coarse structure generation, sparse latent refinement, and final 3D asset decoding.
(b) \textbf{Temporal-Structural Sensitivity-Aware Cache} uses \textit{Timestep-Dependent Threshold} and \textit{Occupancy-Feedback Calibration} to determine when full computation is needed.
\textbf{Evolution-Risk-Aware Damped Extrapolation} adjusts cached-state predictions according to trajectory risk in both generation stages.
\textbf{Spectral-Rank Block-Sparse Attention} uses spectral priors from the coarse structure to route attention across blocks during latent refinement.}
\label{fig:overview}
\end{figure*}

\section{Preliminaries}
\label{sec:prelim}




\subsection{SAM3D Pipeline and Computational Cost Analysis.}
SAM3D\cite{sam3d} takes an image $I$ and an object mask $M$ as input.
The Sparse Structure Generator (SSG) predicts a coarse
structural latent $o$ and global layout parameters $(R,t,s)$,
denoting rotation, translation, and scale, respectively.
The Sparse Structure Decoder (SSD) maps $o$ to occupancy
logits $\Phi$ ($\mathrm{logits} > 0$), whose positive entries define the coarse structural
occupancy $O$. Conditioned on $(I,M,O)$, the Sparse Latent
Generator (SLaT) produces a refined latent $Z$ encoding
detailed geometry and appearance, which is subsequently
decoded into meshes or Gaussian splats.

Table~\ref{tab:parameters} summarizes the computational
costs of these components. Inference is dominated by
iterative denoising in SSG and SLaT, together with mesh
decoding over large sparse token sequences. Detailed pipeline descriptions and computational cost analyses
are provided in Section~3 (Preliminaries) of our conference
version~\cite{feng2026fast}.

\subsection{Shared Architectural Paradigm.}
Beyond SAM3D, MV-SAM3D~\cite{mvsam3d},
TRELLIS~\cite{trellis}, and TRELLIS.2~\cite{trellis-s2}
share a structure-first, coarse-to-fine generation paradigm:
a coarse structural latent is first generated and decoded
into sparse spatial support, upon which subsequent latent
generation synthesizes detailed geometry and appearance.
Specifically, MV-SAM3D extends SAM3D with adaptive
multi-view fusion\cite{trellis,mvsam3d} of view-conditioned velocity predictions.
TRELLIS introduces Structured Latents (SLaT), generating
local latent vectors on a decoded sparse voxel structure.
TRELLIS.2 adopts O-Voxel to represent fine-grained geometry
and PBR materials\cite{burley2012physically}, while retaining sparse structure
generation followed by geometry and material generation.
These shared characteristics define the class of 3D
generative models targeted by Fast-SAM3Dv2, for which
TS-Cache, ERDE, and SRB-Attn are designed to accelerate
structure generation and subsequent sparse latent generation.

\section{Methods}
\label{sec:method}
Fast-SAM3Dv2 integrates three complementary mechanisms,
as illustrated in Fig.~\ref{fig:overview}(b).
TS-Cache governs occupancy-feedback diffusion step caching,
ERDE regulates cache extrapolation according to trajectory
reliability, and SRB-Attn guides the allocation of spatial
interactions in sparse attention.
As shown in Fig.~\ref{fig:overview}(a), TS-Cache operates
in SSG, ERDE supports cache prediction in both SSG and
SLaT, and SRB-Attn accelerates attention during
full-computation steps in SLaT.

\begin{table}[h!]
\caption{Module-wise inference characteristics of SAM3D components.}
\label{tab:parameters}
\begin{center}
\resizebox{0.97\linewidth}{!}{
\begin{tabular}{r|ccccc}
\toprule
 & SSG & SSD & SLaT & Mesh Dec. & Others \\
\midrule

Params (M) 
& 1033.6 & 281.0 & 600.4 & 90.9 & -- \\

Tokens 
& 5000 & 4096 & 26892 & 26335 & -- \\

Steps 
& 25 & -- & 25 & -- & -- \\

Latency (s)
& 4.09 
& 0.02 
& 9.72 
& 13.82 
& 3.37 \\

FLOPs (T)
& 95.757 
& 0.406
& 219.787 
& 324.043 
& -- \\

\bottomrule
\end{tabular}}
\end{center}
\end{table}

\subsection{Temporal-Structural Sensitivity-Aware Cache}

\begin{figure}[t]
    \centering
    \includegraphics[width=\linewidth]{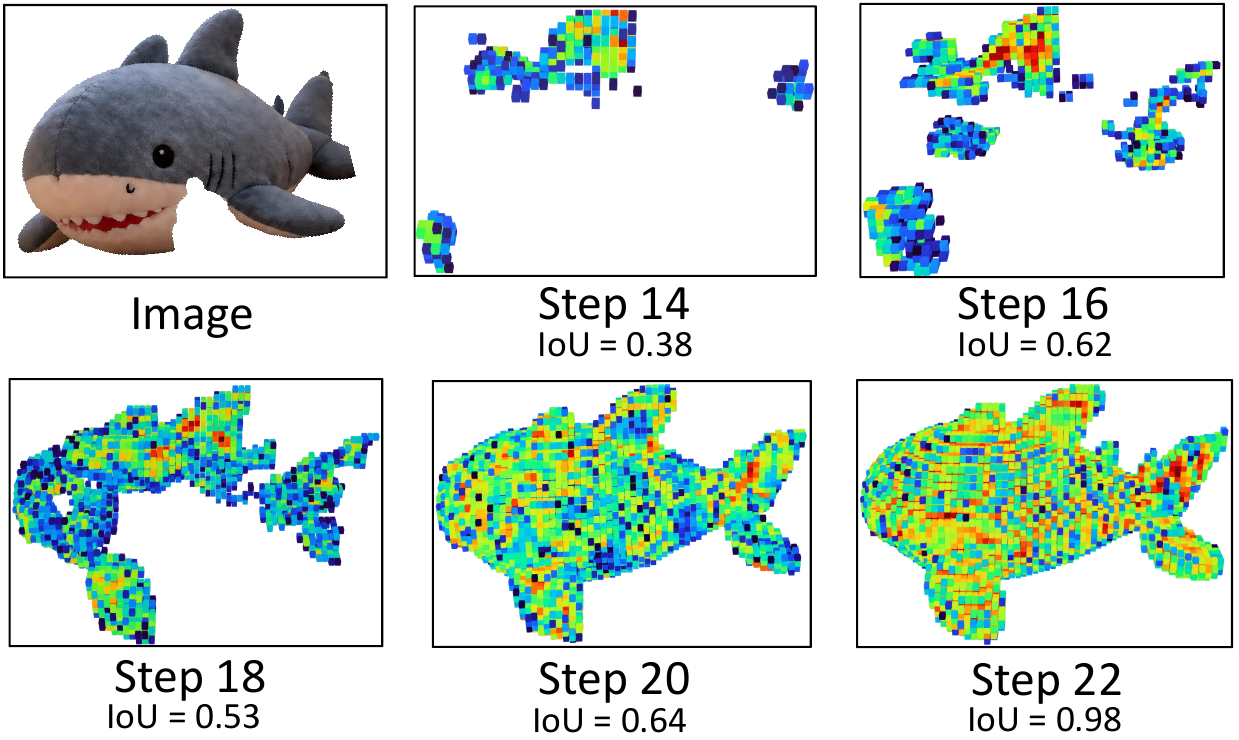}
\caption{\textbf{Changes in coarse structural occupancy across generation steps.} Higher IoU indicates greater structural similarity and smaller changes between consecutive full-computation anchors.}
    \label{fig:insight-tfscache}
\end{figure}

\begin{figure}[t]
    \centering
    \includegraphics[width=\linewidth]{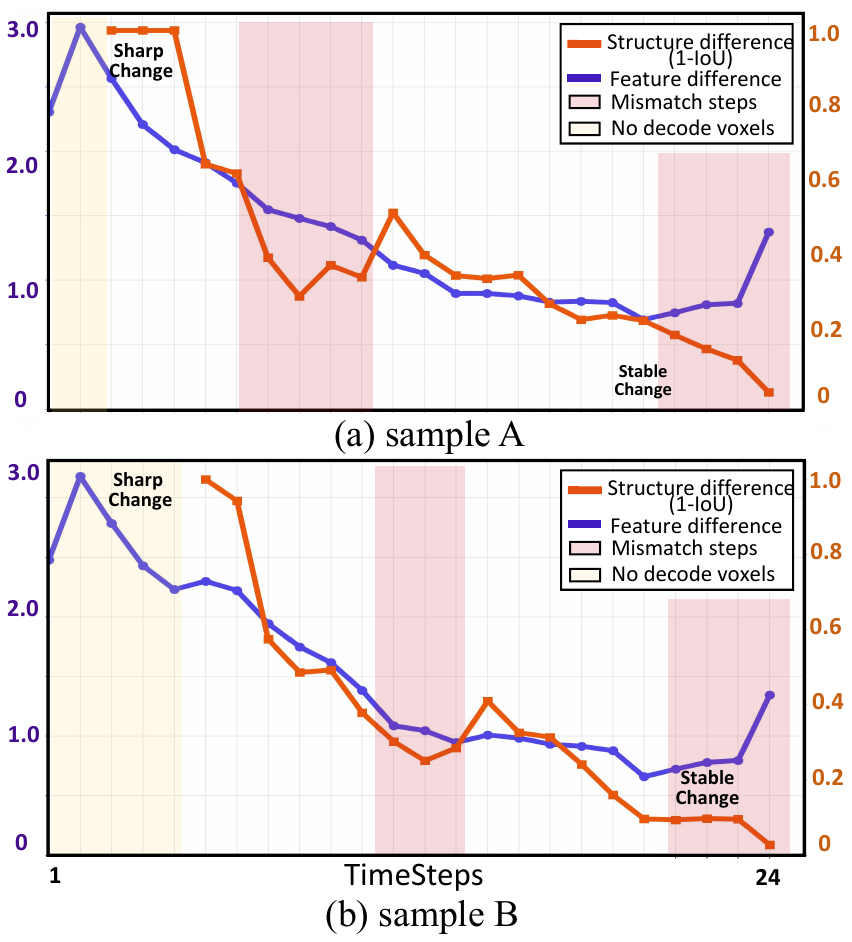}
\caption{\textbf{Inconsistency risk.} Comparison of feature variations and occupancy changes during SSG. Highlighted regions show discrepancies, indicating feature similarity alone may overlook structural changes.}
    \label{fig:insight-tfscache3}
\end{figure}

The SSG stage predicts a structural latent $o$, which SSD decodes into coarse occupancy $O$ to provide spatial support for subsequent geometry and appearance generation.
As discussed in the introduction, \textit{inconsistency risk} arises when intermediate feature variations do not faithfully reflect changes in decoded structures.
Fig.~\ref{fig:insight-tfscache} illustrates the structural formation and stabilization of $O$ throughout generation, while Fig.~\ref{fig:insight-tfscache3} provides evidence of this risk by revealing discrepancies between feature variations and occupancy changes at several generation steps.
Consequently, feature similarity alone, as used in existing caching strategies~\cite{teacache,dicache}, cannot reliably determine when full computation is needed to preserve structural refinement.

To address inconsistency risk, we propose Temporal-Structural Sensitivity-Aware Cache (TS-Cache), an occupancy-feedback-guided caching method for SSG.
TS-Cache combines temporal dynamics, feature variations, and structural feedback to adaptively schedule full computation and cache reuse.
Specifically, a timestep-dependent threshold regulates computation allocation across generation steps, while feedback from decoded occupancy $O$ calibrates the feature variations used for scheduling.
This combination makes cache decisions responsive to structural changes that feature similarity alone may overlook.

\subsubsection{Shallow-Probe-Based Cache Prediction}
Let $L$ denote the total number of Transformer blocks
in the SSG backbone, and let $\mathbf{h}^{l}_{t}$ denote
the hidden feature after block $l$ at diffusion timestep
$t$, with $\mathbf{h}^{0}_{t}$ being the backbone input.
The cache branch uses shallow probes\cite{dicache} to predict the
final hidden feature $\mathbf{h}^{L}_{t}$.
Let $a$ and $a^{-}$ denote the timesteps of the two most
recent full-computation anchors, with $a$ being the latest.
At a full-computation anchor $a$, the deep residual is
defined as
\begin{equation}
\mathbf{R}_{a}
=
\mathbf{h}^{L}_{a}
-
\mathbf{h}^{0}_{a},
\end{equation}
where $\mathbf{h}^{0}_{a}$ and $\mathbf{h}^{L}_{a}$ denote
the input and final hidden features of the Transformer
backbone, respectively.

At each timestep $t$, we execute the first $\ell_p$
Transformer blocks to obtain a shallow probe
$\mathbf{p}_{t}=\mathbf{h}^{\ell_p}_{t}$, with $\ell_p=1$
in our implementation. Its residual is
\begin{equation}
\mathbf{Q}_{t}
=
\mathbf{p}_{t}
-
\mathbf{h}^{0}_{t}.
\end{equation}
The relative evolution magnitude is estimated by comparing
the current probe residual with those at the two anchors:
\begin{equation}
\gamma_t
=
\frac{
L_1(\mathbf{Q}_{t},\mathbf{Q}_{a})
}{
L_1(\mathbf{Q}_{a},\mathbf{Q}_{a^{-}})
},
\end{equation}
where $L_1(\cdot,\cdot)$ denotes the normalized $\ell_1$
distance. We use this probe-derived factor to scale the
historical deep residual increment:
\begin{equation}
\hat{\mathbf{R}}_{t}
=
\mathbf{R}_{a}
+
\gamma_t
(\mathbf{R}_{a}-\mathbf{R}_{a^{-}}).
\end{equation}
The final hidden feature at timestep $t$ is then
approximated as
\begin{equation}
\hat{\mathbf{h}}^{L}_{t}
=
\mathbf{h}^{0}_{t}
+
\hat{\mathbf{R}}_{t},
\end{equation}
bypassing the remaining $L-\ell_p$ Transformer blocks.

\subsubsection{Timestep-Dependent Threshold}
A fixed caching threshold imposes the same tolerance
for feature variation throughout generation, despite
the changing requirements of structural formation and
refinement. To accommodate these differences, we use
a dynamic threshold\cite{kahatapitiya2024adacache} during early generation and gradually
relax it as sampling progresses.

Let $\mathcal{C}$ denote the set of SSG branches, and
let $t^{-}$ denote the immediately preceding sampling
timestep. The relative variation of shallow probe
features is measured as
\begin{equation}
\delta_t
=
\frac{1}{|\mathcal{C}|}
\sum_{b\in\mathcal{C}}
\frac{
\operatorname{MAE}
\left(
\mathbf{p}_{t}^{(b)}
-
\mathbf{p}_{t^{-}}^{(b)}
\right)
}{
\operatorname{MAE}
\left(
\mathbf{p}_{t^{-}}^{(b)}
\right)+\epsilon
},
\end{equation}
where $\epsilon$ is a small constant for numerical
stability.

We define the timestep-dependent caching threshold as
\begin{equation}
\tau_t
=
\tau_{\max}
\beta^{1-\frac{k_t}{T-1}},
\qquad
0<\beta\leq1,
\end{equation}
where $T$ is the total number of sampling steps,
$k_t\in\{0,\ldots,T-1\}$ denotes the sampling index
at timestep $t$, and $\tau_{\max}$ is the maximum
threshold. For $\beta<1$, the threshold increases
from $\beta\tau_{\max}$ to $\tau_{\max}$, imposing
more conservative caching during early structural
formation and allowing greater computation reduction
during later refinement.

\subsubsection{Occupancy-Feedback Calibration}
As shown in Fig.~\ref{fig:insight-tfscache3},
variations in intermediate features do not consistently
reflect changes in decoded occupancy. We therefore
incorporate occupancy feedback to calibrate the
feature variation used for cache scheduling.

At a full-computation anchor $a$, the Sparse Structure
Decoder (SSD) maps the structural latent $\mathbf{o}_a$
to occupancy logits:
\begin{equation}
\mathbf{I}_a
=
D_{\mathrm{SSD}}(\mathbf{o}_a).
\end{equation}
The coarse structural occupancy is obtained by
thresholding these logits:
\begin{equation}
\mathbf{O}_a(q)
=
\mathbb{I}\!\left(\mathbf{I}_a(q)>0\right),
\end{equation}
where $q$ denotes a voxel location and $\mathbb{I}(\cdot)$
is the indicator function. This discrete mapping can
convert small latent variations into changes in spatial
support, particularly at locations whose logits are
close to zero.

To quantify structural evolution, we compute the
occupancy intersection-over-union between the two
most recent full-computation anchors $a$ and $a^{-}$:
\begin{equation}
\mathrm{IoU}_a
=
\frac{
|\mathbf{O}_a \cap \mathbf{O}_{a^{-}}|
}{
|\mathbf{O}_a \cup \mathbf{O}_{a^{-}}|
},
\end{equation}
where the set operations are applied to the occupied
voxel locations of the corresponding representations.
Here, $\mathrm{IoU}_a$ measures the similarity between
successive decoded occupancy structures rather than
agreement with ground-truth geometry. A larger value
indicates greater spatial overlap and less structural
change between anchors, complementing the visualization
of occupancy evolution in Fig.~\ref{fig:insight-tfscache}.

To account for different anchor intervals, we define
the structural calibration coefficient as
\begin{equation}
g_a
=
1-\mathrm{IoU}_a^{1/\Delta k},
\end{equation}
where $\Delta k=k_a-k_{a^{-}}$ denotes the number of
sampling steps between the two anchors. We then use
occupancy feedback to calibrate the feature variation:

\begin{equation}
\widetilde{\delta}_t
=
g_{a}\delta_t,
\end{equation}
 The resulting
$\widetilde{\delta}_t$ incorporates decoded structural
changes into the feature-based scheduling criterion,
assigning greater weight to feature variations when
the occupancy structure exhibits larger changes.

\subsubsection{Computation Scheduling}
The calibrated feature variations are accumulated
since the latest full-computation anchor $a$:
\begin{equation}
E_t
=
\sum_{s=a+1}^{t}\widetilde{\delta}_s.
\end{equation}
The accumulated error determines the execution path:
\begin{equation}
\mathbf{h}^{L}_{t}
=
\begin{cases}
F_{1:L}(\mathbf{h}^{0}_{t},e(t),\mathbf{c}),
&
E_t\geq\tau_t,
\\[5pt]
\mathbf{h}^{0}_{t}+\hat{\mathbf{R}}_{t},
&
E_t<\tau_t.
\end{cases}
\end{equation}
After full computation, the current state becomes
the new anchor, the occupancy feedback is updated,
and the accumulated error is reset.

\subsection{ERDE: Evolution-Risk-Aware Damped Extrapolation}
\begin{figure}[t]
    \centering
    \includegraphics[width=\linewidth]{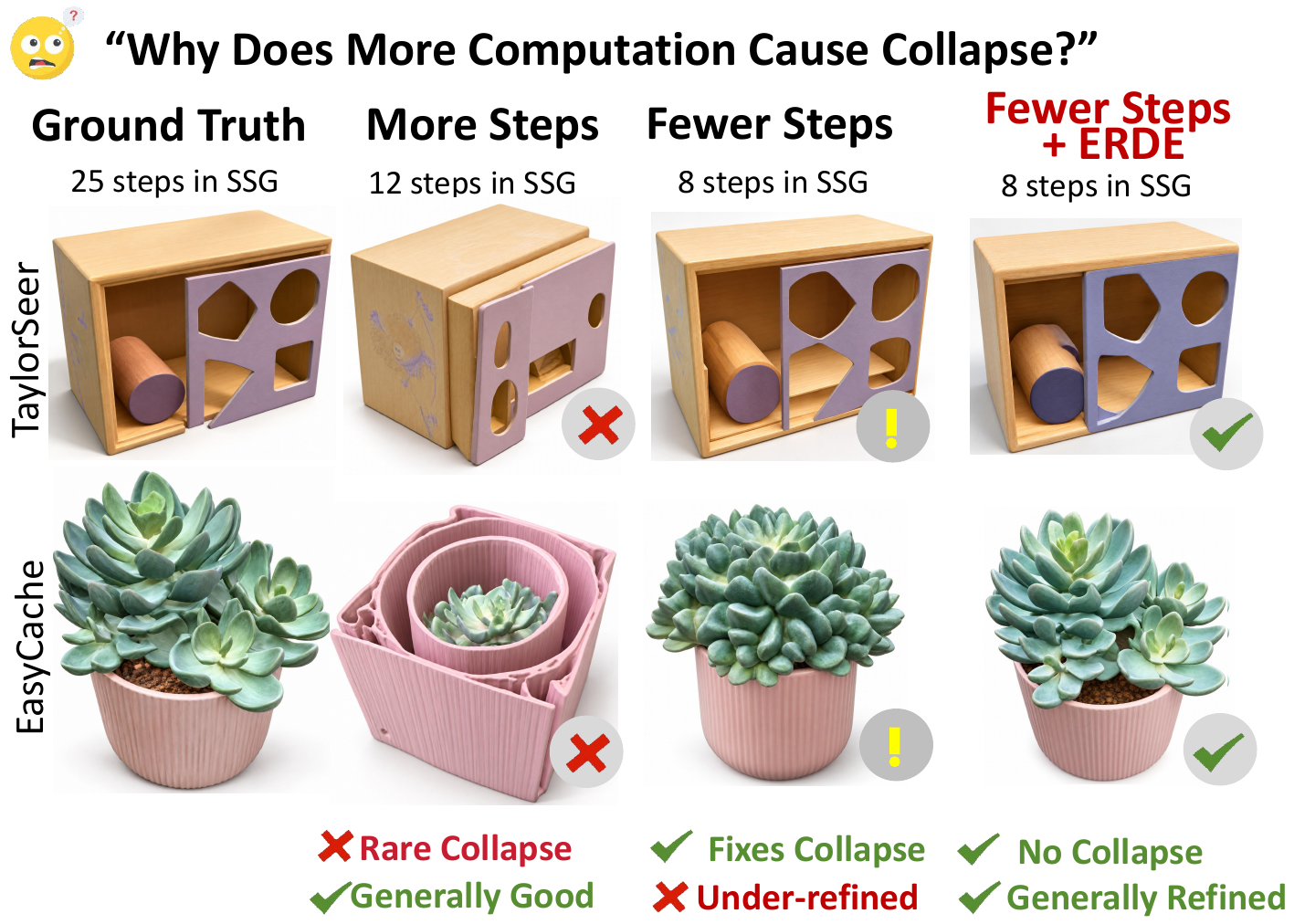}
\caption{\textbf{Generation quality under different
computation budgets.} (a) Fixed-interval TaylorSeer
extrapolation. (b) Adaptive EasyCache scheduling.
Both exhibit quality collapse in some samples
as the computation budget increases.}
    \label{fig:insight-erde}
\end{figure}

\begin{figure}[t]
    \centering
    \includegraphics[width=\linewidth]{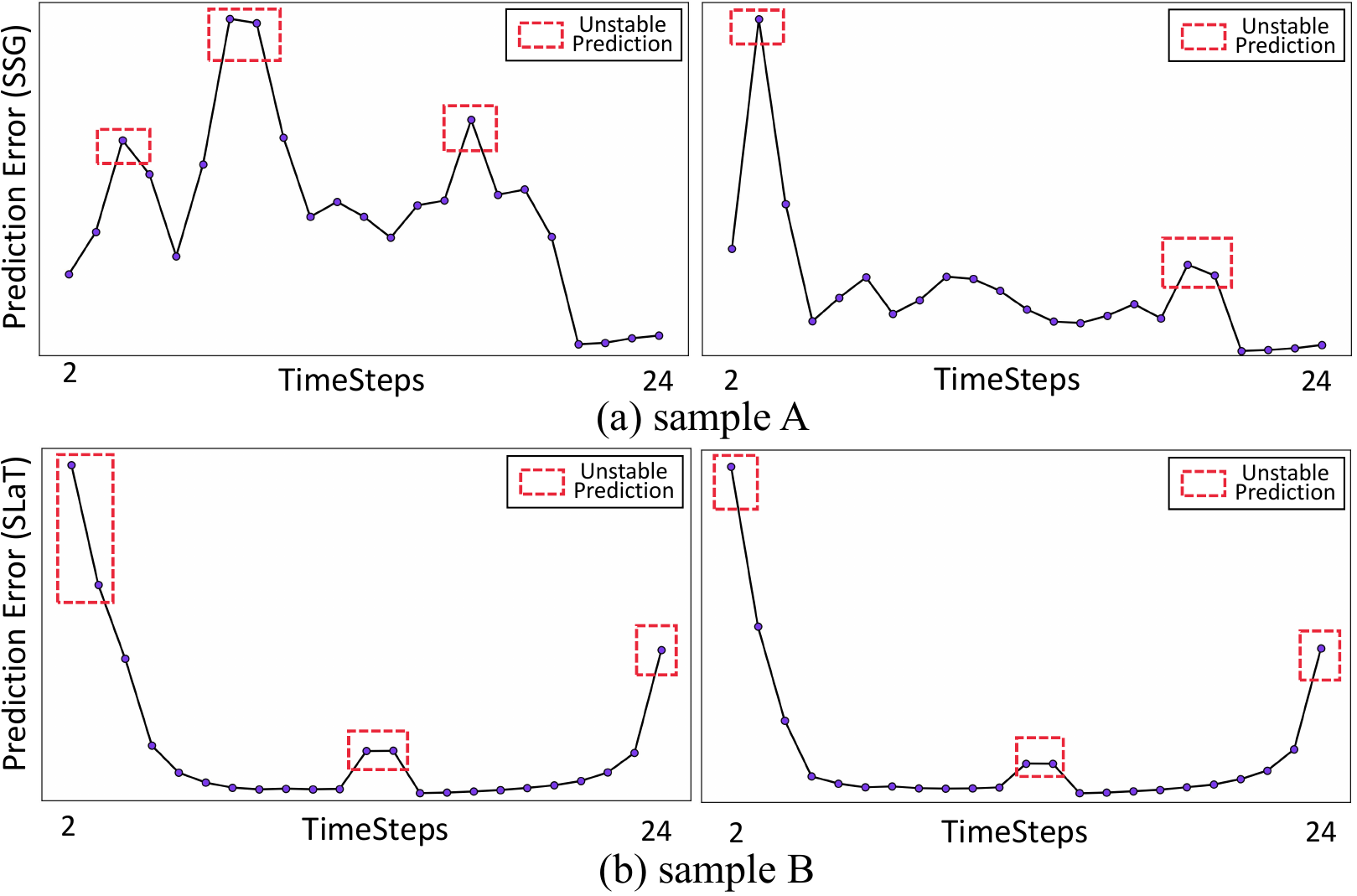}
\caption{\textbf{Step-wise extrapolation error.}
Errors measure the discrepancy between predicted
and full-computation outputs at each step.
Red regions mark unstable extrapolation steps.}
    \label{fig:insight-erde2}
\end{figure}

\begin{figure}[t]
    \centering
    \includegraphics[width=\linewidth]{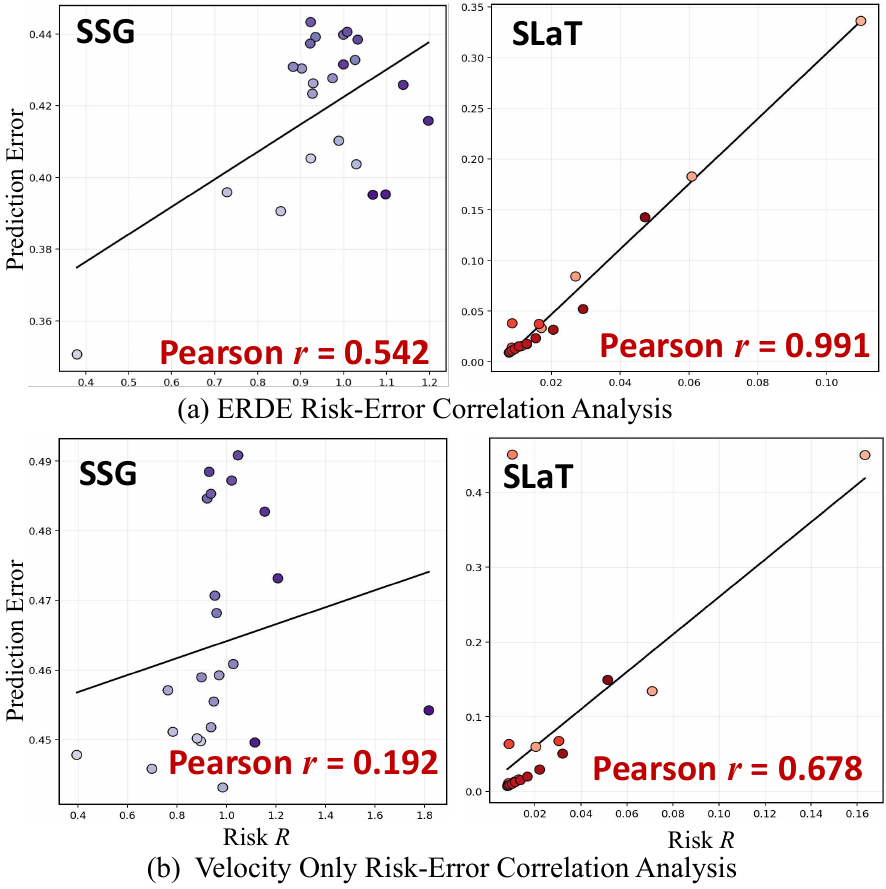}
\caption{\textbf{Correlation with extrapolation error.} (a) ERDE evolution risk. (b) Velocity variation alone. ERDE shows stronger Pearson correlation with extrapolation error in both SSG and SLaT.}
    \label{fig:insight-erde3}
\end{figure}

Cache-based acceleration methods extrapolate intermediate
states from historical full-computation anchors\cite{teacache,hicache,ma2024deepcache}, bypassing
network evaluations at cached steps.
However, they do not explicitly model \textit{trajectory
evolution risk}.
When evolution across anchor states becomes unstable,
the inferred trends can provide unreliable extrapolation
directions, causing cached predictions to deviate from
the underlying generation trajectory and accumulate errors.

To address this risk, we propose Evolution-Risk-Aware
Damped Extrapolation (ERDE), an adaptive damping method
that assesses extrapolation reliability using evolution
signals from anchors and available shallow probes.
ERDE estimates evolution risk and adaptively damps
unreliable extrapolated increments, mitigating prediction
drift and error accumulation while retaining efficient
cached execution.

\subsubsection{Trajectory Instability and Extrapolation Reliability}
Increasing the computation budget in cache-based
acceleration is generally expected to improve generation
quality. However, in SAM3D, we observe that allocating
more computation to certain samples can instead induce
severe structural collapse. This phenomenon occurs under
both fixed-interval extrapolation and adaptive cache
scheduling, as shown in Fig.~\ref{fig:insight-erde}.
Fig.~\ref{fig:insight-erde2} further reveals pronounced
prediction errors at specific generation steps.
Our central observation is that unstable trajectory
evolution undermines extrapolation reliability,
which cannot be ensured by increasing computation alone.

Existing extrapolation methods estimate evolution trends
from historical features at full-computation anchors
and use these trends to predict subsequent cached states.
Given the latest anchor state $\mathbf{z}_a$, this process
can be expressed as
\begin{equation}
\mathbf{z}^{\mathrm{ext}}_t
=
\mathbf{z}_a+\alpha_t\Delta\mathbf{z}_a,
\end{equation}
where $\Delta\mathbf{z}_a$ denotes the evolution increment
estimated from historical anchors and $\alpha_t$ is the
extrapolation scale. These methods implicitly assume
that the estimated trend remains valid throughout
the prediction interval. When evolution across anchor
states becomes unstable, however, the historical trend
may no longer accurately capture subsequent trajectory
dynamics. The extrapolated direction can consequently
deviate from the underlying generation trajectory,
leading to error accumulation and over-extrapolation.

To address this issue, ERDE explicitly assesses
extrapolation reliability and adaptively damps the
predicted increments. By reducing the influence of
unreliable historical trends, ERDE mitigates prediction
drift while retaining efficient extrapolation during
stable trajectory evolution.

\subsubsection{Risk-Regularized Unified Damping}

To quantify the reliability of extrapolated trajectories, we analyze the evolution risk from the perspective of local Taylor expansion. Let the continuous evolution trajectory be $\mathbf{z}(t)$, and let the latest reliable anchor be located at $t_a$. Around the anchor point, the trajectory can be decomposed as

\begin{equation}
\mathbf{z}(t)
=
\mathbf{z}_a
+
\Delta t\mathbf{z}'_a
+
\int_{t_a}^{t}(t-s)\mathbf{z}''(s)\mathrm{d}s ,
\end{equation}
where $\Delta t=t-t_a$. This decomposition indicates that extrapolation errors mainly arise from two sources: the deviation between the estimated evolution trend and the actual local dynamics, and the accumulated deviation caused by trajectory curvature.

According to the Taylor remainder, the extrapolation error can be bounded as

\begin{equation}
\left\|
\mathbf{z}^{ext}_t-\mathbf{z}(t)
\right\|_1
\leq
|\Delta t|
\left\|
\Delta\mathbf{v}_t
\right\|_1
+
\frac12
|\Delta t|^2
\sup_{s\in\mathcal I_{a,t}}
\left\|
\mathbf{z}''(s)
\right\|_1 ,
\end{equation}
where $\Delta\mathbf{v}_t=\mathbf{v}_a-\mathbf{z}'(t)$
denotes the evolution direction mismatch. The first term corresponds to the error caused by evolution direction variation, while the second term represents the deviation introduced by trajectory curvature. This decomposition reveals that extrapolation reliability depends on both evolution variation and prediction horizon: the first-order error increases linearly with the prediction distance, whereas the curvature-induced error grows quadratically.

Since the exact velocity and curvature of the generation trajectory are unavailable, we approximate these two error sources using observable evolution variation and trajectory curvature, denoted as $m_t$ and $c_t$, respectively. The prediction horizon is normalized as

\begin{equation}
h_t
=
\left|
\frac{t-t_a}{t_a-t_{a^-}}
\right|.
\end{equation}

Based on this error decomposition, we formulate the evolution risk as

\begin{equation}
R_t
=
h_tm_t
+
\frac12h_t^2c_t ,
\end{equation}
where $m_t$ measures the risk induced by local evolution variation and $c_t$ captures the curvature-related risk. This formulation estimates extrapolation reliability directly from the evolution trajectory without introducing additional 3D-specific priors.

Based on the estimated risk, we introduce a continuous damping coefficient

\begin{equation}
\lambda_t
=
\frac{1}{1+R_t},
\end{equation}

and apply it to the original extrapolation increment:

\begin{equation}
\mathbf{z}^{ERDE}_t
=
\mathbf{z}_a+
\lambda_t\alpha_t\Delta\mathbf{z}_a .
\end{equation}

When the trajectory remains stable and the prediction horizon is short, $R_t$ remains small and $\lambda_t$ approaches one, preserving the original extrapolation capability. In contrast, when the evolution becomes unstable or the prediction horizon increases, the increased risk reduces $\lambda_t$, gradually shrinking the prediction toward the latest reliable anchor. This adaptive damping mechanism suppresses unreliable extrapolation without modifying the original computation scheduling strategy.
As shown in Fig.~\ref{fig:insight-erde3}, the estimated
risk is positively correlated with prediction error
in both SSG and SLaT, supporting its effectiveness
as an indicator of extrapolation reliability.

\subsubsection{Probe-Driven Damping in SSG}

\begin{figure}[t]
    \centering
    \includegraphics[width=\linewidth]{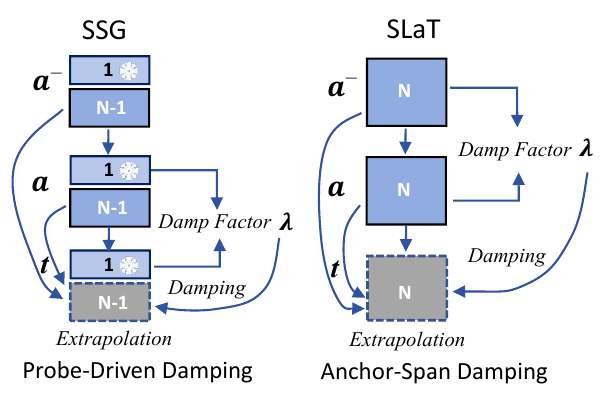}
\caption{\textbf{Stage-specific damping in ERDE.}
SSG uses shallow probes to guide damping of deep
residual extrapolation, while SLaT uses full-computation
anchors and the prediction horizon to guide damping
of velocity extrapolation.}
    \label{fig:ss_slat}
\end{figure}

In SSG, TS-Cache skips deep Transformer blocks while
retaining lightweight shallow probes at cached steps.
As illustrated in Fig.~\ref{fig:ss_slat}, these probes
provide step-wise trajectory observations to estimate
evolution risk and guide extrapolation damping.

Specifically, for each feature branch $b\in\mathcal{C}$, let
$H_{t}^{0,(b)}$ and $P_{t}^{(b)}$ denote the input hidden state and
the output feature of the shallow probe at step $t$, respectively.
The probe residual is defined as
\begin{equation}
Q_{t}^{(b)}=P_{t}^{(b)}-H_{t}^{0,(b)} .
\end{equation}

Different from SLaT caching, where only full-computation anchors are
available, SSG obtains intermediate observations from shallow probes
during cached execution. Therefore, the evolution variation term is
estimated online by
\begin{equation}
m_{t}^{(b)}
=
\frac{
L_1(Q_{t}^{(b)},Q_{a}^{(b)})
}{
L_1(Q_{a}^{(b)},Q_{a^-}^{(b)})
},
\end{equation}
where $a^-$ and $a$ denote the two latest full-computation anchors.

The local trajectory curvature is further estimated from consecutive
probe observations:
\begin{equation}
c_{t}^{(b)}
=
L_1(u_{t}^{(b)},u_{p_1}^{(b)}),
\end{equation}
where $u_t^{(b)}$ denotes the local evolution slope of the probe
residual.

The evolution risk and damping coefficient are then computed as
\begin{equation}
R_t^{(b)}
=
m_t^{(b)}
+
\frac{1}{2}c_t^{(b)},
\end{equation}

Finally, the extrapolated deep residual is corrected by the adaptive
damping factor:
\begin{equation}
\hat{D}_{t}^{(b)}
=
D_{a}^{(b)}
+
\lambda_{t}^{(b)}
(D_{\mathrm{ext},t}^{(b)}-D_{a}^{(b)}).
\end{equation}

By exploiting continuously available probe signals, ERDE in SSG
performs step-wise trajectory regulation and suppresses unreliable
extrapolation before structural errors accumulate.

\subsubsection{Anchor-Span Damping in SLaT}

Unlike SSG, cached steps in SLaT bypass the complete denoising
backbone and cannot access probe features, as shown in
Fig.~\ref{fig:ss_slat}. Following Fast-SAM3D~\cite{feng2026fast},
we retain the original Dynamic Adaptive Step Caching strategy
for cache scheduling and anchor refreshing. ERDE only regulates
cached trajectory prediction without modifying the scheduling policy.

Given the latest two full-computation anchors $a^-$ and $a$, the local
evolution direction is estimated from their velocity predictions:
\begin{equation}
s_a=
\frac{v_a-v_{a^-}}
{t_a-t_{a^-}} .
\end{equation}

The evolution variation and trajectory curvature are approximated as
\begin{equation}
m_a=L_1(v_a,v_{a^-}),
\quad
c_a=L_1(s_a,s_{a^-}).
\end{equation}

For a cached step $t$, the normalized prediction horizon is defined as
\begin{equation}
h_t=
\left|
\frac{t-t_a}
{t_a-t_{a^-}}
\right|.
\end{equation}

The evolution risk is then calculated according to Eq.~(19), and the
original extrapolation is adaptively adjusted:
\begin{equation}
\hat v_t
=
v_a+\lambda_t(v_{\mathrm{ext},t}-v_a).
\end{equation}

Since SLaT lacks intermediate observations during cached execution,
the prediction horizon gradually increases with consecutive skipped
steps. ERDE therefore suppresses unreliable long-range extrapolation
while preserving stable short-range trajectory evolution.

\subsection{SRB-Attn: Spectral-Rank Block-Sparse Attention}
\begin{figure}[t]
    \centering
    \includegraphics[width=\linewidth]{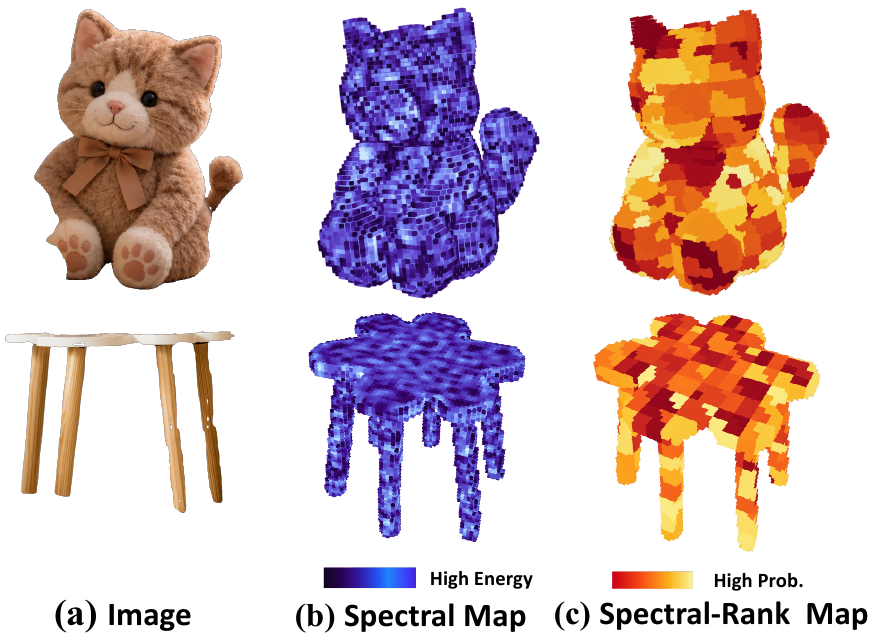}
\caption{\textbf{Visualization of spectral priors and rank-guided block routing.}
(a) Input image. (b) Structural spectral map. (c) Spectral-rank routing map.}
    \label{fig:insight-srb}
\end{figure}

Beyond step-level acceleration, each full-computation
step in SLaT still incurs quadratic self-attention costs
over long sparse 3D token sequences.
Token reduction methods~\cite{bolya2023token,huang2025fast3d} discard or
merge tokens, potentially compromising geometric information.
Conventional block-sparse attention~\cite{chen2025flash3d,wu2024ptv3}
preserves tokens but primarily allocates interactions
according to spatial locality.
These strategies can introduce \textit{complexity risk}
when limited interactions fail to meet the refinement
requirements of structurally complex regions.

To address complexity risk, we propose Spectral-Rank
Block-Sparse Attention (SRB-Attn), which preserves the
complete token set while reducing redundant interactions.
SRB-Attn extracts spectral priors from the coarse SSG
structure to rank block importance and guide probabilistic
global attention routing.
This design prioritizes structurally important regions
while preserving local interactions and limiting
unnecessary global computation.

\subsubsection{Spectral-Guided Block Importance}

The coarse structural occupancy $O$ decoded by SSD
defines the spatial support for subsequent geometry
and appearance generation in SLaT. SRB-Attn extracts
structural spectral priors from $O$ through Fourier
analysis to characterize regional geometric complexity.
These priors are converted into block-level importance
scores, providing cross-stage guidance for attention
allocation during SLaT generation.

Using positive occupancy logits $\Phi$, we compute
structural spectral scores for all tokens through
high-pass filtering in the Fourier domain, building
on the spectral analysis in
Fast-SAM3D~\cite{feng2026fast}:
\begin{equation}
\mathbf{s}
=
\left|
\mathcal{F}^{-1}\!\left(
\mathbf{H}_{\mathrm{hp}}
\odot
\mathcal{F}(\Phi)
\right)
\right|,
\end{equation}
where $\mathcal{F}$ and $\mathcal{F}^{-1}$ denote
the 3D Fourier transform and its inverse,
$\mathbf{H}_{\mathrm{hp}}$ is a high-pass filter,
and $\odot$ denotes element-wise multiplication.

We serialize the tokens using Morton \cite{morton1966computer}
ordering and store the reordered sequence contiguously
in memory. The sequence is partitioned into
approximately equal-sized contiguous blocks
$\{\mathcal{B}_b\}_{b=1}^{B}$, grouping spatially
proximate tokens into attention units.
Each block is assigned the root-mean-square score
of its tokens:
\begin{equation}
S_b
=
\sqrt{
\frac{1}{|\mathcal{B}_b|}
\sum_{i\in\mathcal{B}_b}s_i^2
}.
\end{equation}
Larger $S_b$ indicates stronger high-frequency
structural responses and higher priority in
attention routing.

\begin{figure}[t]
    \centering
    \includegraphics[width=\linewidth]{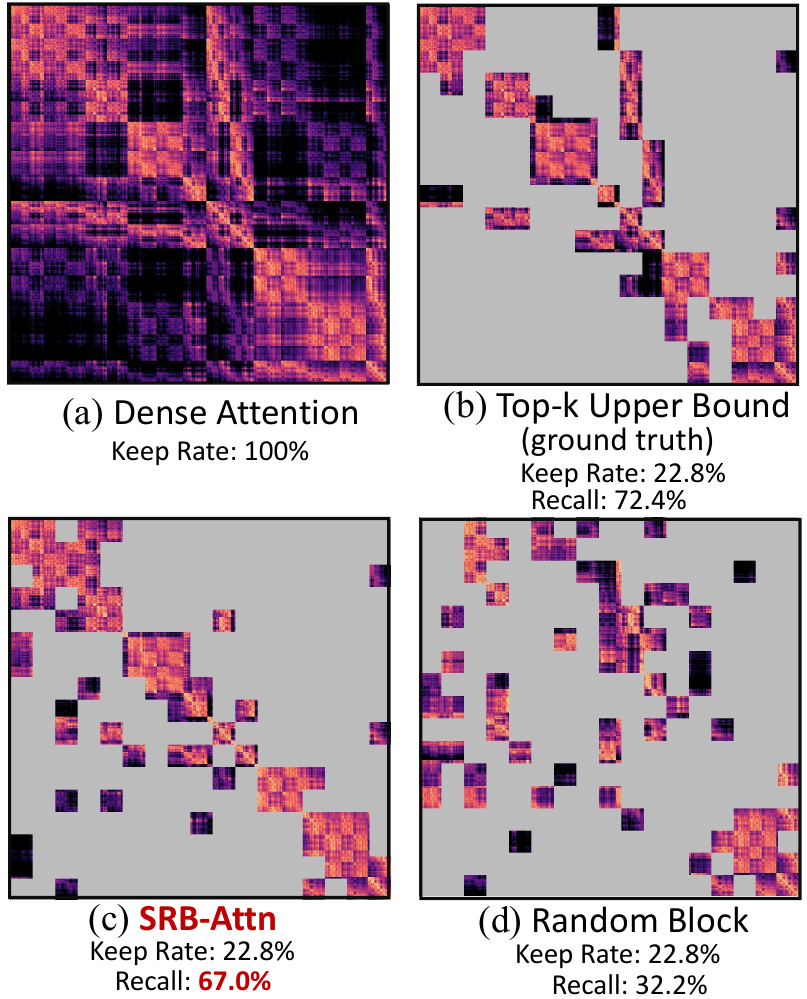}
\caption{\textbf{Attention retention at matched sparsity.} (a) Dense attention. (b) Top-$k$ upper bound. (c) SRB-Attn. (d) Random block routing. At a 22.8\% connection rate, SRB-Attn retains more attention mass than random routing and approaches the top-$k$ reference. Gray regions indicate pruned connections.}
    \label{fig:insight-srb2}
\end{figure}
    
\subsubsection{Spectral-Rank Probabilistic Block Routing}

Block-sparse attention reduces token interactions, but fixed
routing can repeatedly connect each query block to the same
global region across layers.
Existing methods expand cross-group interactions through
varied serialization patterns~\cite{wu2024ptv3} or
bucket-based attention shifts~\cite{chen2025flash3d}.
We keep the Morton-ordered token sequence and block
partition fixed, and vary the global block selected
at each layer.

For a query block $q$, the self block is $q$, and
$\mathcal{L}_q$ contains its $K_{\mathrm{loc}}$ nearest
blocks in the Morton-ordered sequence.
The remaining blocks form the global candidate set
$\Omega_q=\{1,\ldots,B\}\setminus(\{q\}\cup\mathcal{L}_q)$.
At sequence boundaries, we select the next nearest
available blocks so that the local block count remains fixed.

We rank\cite{schaul2015prioritized} all blocks by their spectral importance scores
$S_b$ in descending order and assign each block a sampling
weight
\begin{equation}
w_b=B-r_b+1,
\end{equation}
where $r_b=1$ denotes the highest-ranked block.
For each query block,global block is sampled from
$\Omega_q$ with probability\cite{baker2014adaptive}
\begin{equation}
\pi_{q,b}
=
\frac{w_b}{\sum_{j\in\Omega_q}w_j},
\qquad b\in\Omega_q.
\end{equation}
Structurally important blocks are therefore more likely
to be selected, while every candidate retains a nonzero
probability.
At layer $\ell$, query block $q$ attends to
\begin{equation}
\mathcal{N}_q^{(\ell)}
=
\{q\}
\cup
\mathcal{L}_q
\cup
\mathcal{G}_q^{(\ell)},
\end{equation}
where $\mathcal{G}_q^{(\ell)}$ contains the sampled global
block.
The self and local connections remain fixed, while global
blocks are sampled independently across layers.
Selecting one global block per layer maintains a fixed
block budget.

To quantify cross-layer diversity\cite{roy2021efficient,child2019generating}, let $D_q(M)$ denote
the expected number of distinct global blocks accessed
across $M$ layers, and let $n_q=|\Omega_q|$.
Define $\kappa_q=\sum_{b\in\Omega_q}\pi_{q,b}^{2}$ as
the probability that two independently sampled layers
select the same block.
Then
\begin{equation}
\frac{M}{1+(M-1)\kappa_q}
\leq D_q(M)
\leq \min(M,n_q).
\end{equation}
The upper bound follows because each layer selects one
global block from $n_q$ candidates.
For the lower bound, let $X_b$ count the selections of
block $b$. Cauchy-Schwarz gives
$C_q(M)\geq M^2/\sum_b X_b^2$, where $C_q(M)$ is the
actual distinct-block count.
Using $\mathbb{E}[\sum_b X_b^2]=M+M(M-1)\kappa_q$
and Jensen's inequality yields the stated lower bound.

When $n_q>1$, positive sampling probabilities imply
$\kappa_q<1$, so the lower bound exceeds one for $M>1$
and increases with the layer count.
Compared with fixed routing, which repeatedly accesses
one global block, independent layer-wise sampling
provides greater expected global coverage while
spectral ranking prioritizes important regions.
\subsubsection{Sparse Attention Construction and Execution}

The Morton-ordered block partition and layer-wise routing indices
are constructed once before SLaT inference. At layer $\ell$,
SRB-Attn restricts each query block $q$ to the accessible blocks
$\mathcal{N}_q^{(\ell)}$ defined in Eq.~(35):
\begin{equation}
\mathbf{Y}_q^{(\ell)}
=
\operatorname{Attention}\!\left(
\mathbf{Q}_{\mathcal{B}_q}^{(\ell)},
\mathbf{K}_{\mathcal{N}_q^{(\ell)}}^{(\ell)},
\mathbf{V}_{\mathcal{N}_q^{(\ell)}}^{(\ell)}
\right).
\tag{37}
\end{equation}
Here, $\mathbf{Q}_{\mathcal{B}_q}^{(\ell)}$ contains the queries
of all tokens in block $q$. The keys and values indexed by
$\mathcal{N}_q^{(\ell)}$ contain tokens from the self block,
its local neighbors, and the global block sampled for this layer.
Tokens outside these blocks do not participate in the attention
computation for $q$.

During execution, the query sequence remains fixed, and the
sparse attention kernel accesses the selected K/V blocks
according to the precomputed routing layout\cite{chen2025flash3d}. This avoids
repeated token reordering while retaining structure-guided
global interactions. Fig.~\ref{fig:insight-srb2} shows that, at matched sparsity,
SRB-Attn retains more attention mass than random block
routing and approaches the top-$k$ upper bound,
supporting the effectiveness of spectral-guided allocation.

\section{Experiments}
\begin{table*}[t]
\caption{Comparison of accelerated SAM3D variants in reconstruction quality and inference efficiency. Visual alignment, geometric accuracy, and layout accuracy are evaluated on ISO3D, Toys4K, and SA-3DAO, respectively. \textbf{Bold} indicates the best result.}
\label{tab:main}
\centering
\small
\resizebox{\textwidth}{!}{
\begin{tabular}{l|cccccccccc}
\toprule

\multirow{2}{*}{\textbf{Method}}
& \multicolumn{1}{c}{\textbf{Visual Alignment}}
& \multicolumn{3}{c}{\textbf{Geometric Accuracy}}
& \multicolumn{3}{c}{\textbf{Layout Accuracy}}
& \multicolumn{3}{c}{\textbf{Acceleration}}
\\

\cmidrule(lr){2-2}
\cmidrule(lr){3-5}
\cmidrule(lr){6-8}
\cmidrule(lr){9-11}

&
\makecell{Uni3D$_{\mathbf{\textcolor{red}{\uparrow}}}$}
&
CD$_{\mathbf{\textcolor{red}{\downarrow}}}$
&
$F_1@0.05_{\mathbf{\textcolor{red}{\uparrow}}}$
&
vIoU$_{\mathbf{\textcolor{red}{\uparrow}}}$
&
3D-IoU$_{\mathbf{\textcolor{red}{\uparrow}}}$
&
\makecell{ICP-rot$_{\mathbf{\textcolor{red}{\downarrow}}}$}
&
\makecell{ADD-S\\@0.1$_{\mathbf{\textcolor{red}{\uparrow}}}$}
&
\makecell{Scene Time(s)$_{\mathbf{\textcolor{red}{\downarrow}}}$\\(Speed$_{\mathbf{\textcolor{red}{\uparrow}}}$)}
&
\makecell{Object Time(s)$_{\mathbf{\textcolor{red}{\downarrow}}}$\\(Speed$_{\mathbf{\textcolor{red}{\uparrow}}}$)}
&
FLOPs(T)$_{\mathbf{\textcolor{red}{\downarrow}}}$
\\

\midrule

SAM3D\cite{sam3d}
& 0.369
& 0.022
& 91.52
& 0.531
& 0.396
& 16.73
& 0.688
& 462.3 (1.00$\times$)
& 31.04 (1.00$\times$)
& 639.99
\\

\midrule

+\textit{Random Drop}
& 0.264
& 0.030
& 82.41
& 0.327
& 0.156
& 19.97
& 0.277
& 402.2 (1.15$\times$)
& 15.93 (1.95$\times$)
& 450.42
\\

+\textit{Uniform Merge}
& 0.329
& 0.023
& 89.79
& 0.522
& 0.322
& 18.59
& 0.579
& 366.8 (1.26$\times$)
& 15.43 (2.01$\times$)
& 251.07
\\

+ToCa\cite{zou2024toca}
& \underline{0.357}
& 0.025
& 89.22
& 0.510
& 0.366
& 16.79
& 0.634
& 413.4 (1.12$\times$)
& 25.23 (1.23$\times$)
& 515.66
\\

+Fast3Dcache\cite{yang2025fast3dcache}
& 0.352
& \underline{0.022}
& 90.42
& 0.505
& 0.010
& 54.36
& 0.011
& 443.3 (1.04$\times$)
& 30.14 (1.03$\times$)
& 532.98
\\

+Flash3D\cite{chen2025flash3d}
& 0.322
& \underline{0.022}
& 90.48
& 0.527
& \underline{0.383}
& 16.55
& 0.623
& 379.2 (1.21$\times$)
& 30.25 (1.02$\times$)
& 593.41
\\

+STA\cite{zhang2025fastSTA}
& 0.344
& \underline{0.022}
& 90.33
& 0.520
& 0.381
& 16.43
& 0.635
& 400.9 (1.15$\times$)
& 32.95 (0.94$\times$)
& 598.77
\\

+DiCache\cite{dicache}
& 0.353
& 0.026
& 87.98
& 0.475
& 0.146
& 50.46
& 0.269
& 318.8 (1.45$\times$)
& 19.27 (1.61$\times$)
& 484.52
\\

+TeaCache\cite{teacache}
& 0.352
& 0.023
& \underline{91.27}
& 0.527
& 0.372
& 18.07
& 0.656
& 270.1 (1.71$\times$)
& 22.30 (1.39$\times$)
& 450.23
\\

+TaylorSeer\cite{taylorseer}
& 0.354
& 0.023
& 91.18
& 0.533
& 0.381
& 15.69
& 0.656
& 265.6 (1.74$\times$)
& 22.93 (1.35$\times$)
& 448.69
\\

+EasyCache\cite{easycache}
& 0.316
& 0.036
& 80.89
& 0.396
& 0.148
& 52.24
& 0.258
& 244.9 (1.89$\times$)
& 23.11 (1.34$\times$)
& 459.62
\\

Fast-SAM3D\cite{feng2026fast}
& 0.342
& \underline{0.022}
& 91.06
& \underline{0.535}
& 0.375
& \underline{15.47}
& \underline{0.657}
& \underline{229.7 (2.01$\times$)}
& \underline{11.60 (2.67$\times$)}
& \underline{201.78}
\\

\rowcolor{mycolor!30}
\textbf{Fast-SAM3Dv2}
& \textbf{0.358}
& \textbf{0.022}
& \textbf{91.50}
& \textbf{0.544}
& \textbf{0.397}
& \textbf{15.11}
& \textbf{0.668}
& \textbf{218.8 (2.11$\times$)}
& \textbf{10.10 (3.08$\times$)}
& \textbf{187.92}
\\

\bottomrule

\end{tabular}
}
\end{table*}

\begin{table*}[t]
\caption{Comparison of accelerated MV-SAM3D variants in reconstruction quality and inference efficiency. Visual alignment is evaluated on ISO3D, geometric accuracy on multi-view Toys4K, and layout accuracy on ADT. \textbf{Bold} indicates the best result.}

\label{tab:mv_sam3d}
\centering
\small
\resizebox{\textwidth}{!}{
\begin{tabular}{l|cccccccc}
\toprule

\multirow{2}{*}{\textbf{Method}}
& \multicolumn{1}{c}{\textbf{Visual Alignment}}
& \multicolumn{3}{c}{\textbf{Geometric Accuracy}}
& \multicolumn{2}{c}{\textbf{Layout Accuracy}}
& \multicolumn{2}{c}{\textbf{Acceleration}}
\\

\cmidrule(lr){2-2}
\cmidrule(lr){3-5}
\cmidrule(lr){6-7}
\cmidrule(lr){8-9}

&
\makecell{Uni3D$_{\mathbf{\textcolor{red}{\uparrow}}}$}
&
CD$_{\mathbf{\textcolor{red}{\downarrow}}}$
&
$F_1@0.05_{\mathbf{\textcolor{red}{\uparrow}}}$
&
vIoU$_{\mathbf{\textcolor{red}{\uparrow}}}$
&
3D-IoU$_{\mathbf{\textcolor{red}{\uparrow}}}$
&
ICP-rot$_{\mathbf{\textcolor{red}{\downarrow}}}$
&

\makecell{Time(s)$_{\mathbf{\textcolor{red}{\downarrow}}}$(Speed$_{\mathbf{\textcolor{red}{\uparrow}}}$)}
&
Memory(GB)$_{\mathbf{\textcolor{red}{\downarrow}}}$
\\

\midrule

MV-SAM3D\cite{mvsam3d}
& 0.368
& 0.016
& 95.85
& 0.638
& 0.427
& 18.16
& 641.2 (1.00$\times$)
& 29.92
\\
\midrule

+ToCa\cite{zou2024toca}
& \underline{0.362}
& 0.024
& 92.77
& 0.587
& 0.325
& 20.01
& 487.9 (1.31$\times$)
& \textbf{19.46}
\\

+Fast3Dcache\cite{yang2025fast3dcache}
& 0.343
& 0.026
& 88.12
& 0.317
& 0.294
& 21.42
& 610.7 (1.05$\times$)
& 25.62
\\

+Flash3D\cite{chen2025flash3d}
& 0.325
& 0.018
& 93.65
& 0.634
& 0.401
& 19.21
& 543.4 (1.18$\times$)
& 30.25
\\

+STA\cite{zhang2025fastSTA}
& 0.348
& 0.019
& 93.22
& 0.633
& \underline{0.404}
& 19.45
& 572.5 (1.12$\times$)
& 30.43
\\

+DiCache\cite{dicache}
& 0.354
& 0.020
& 92.62
& 0.572
& 0.245
& 26.34
& 442.2 (1.45$\times$)
& 25.77
\\

+TeaCache\cite{teacache}
& 0.355
& 0.019
& 95.13
& 0.623
& 0.369
& 19.96
& 421.9 (1.52$\times$)
& 26.41
\\

+TaylorSeer\cite{taylorseer}
& 0.361
& 0.019
& 95.22
& 0.629
& 0.373
& 19.35
& 433.2 (1.48$\times$)
& 24.32
\\

Fast-MVSAM3D\cite{feng2026fast}
& 0.356
& \underline{0.017}
& \underline{95.62}
& \underline{0.635}
& 0.388
& \underline{19.06}
& \underline{237.9 (2.69$\times$)}
& 20.67
\\

\rowcolor{mycolor!30}
\textbf{Ours}
& \textbf{0.365}
& \textbf{0.016}
& \textbf{96.18}
& \textbf{0.645}
& \textbf{0.416}
& \textbf{18.33}
& \textbf{228.5 (2.80$\times$)} 
& \underline{20.45}
\\

\bottomrule

\end{tabular}
}
\end{table*}

\begin{table*}[t]
\caption{Comparison of accelerated TRELLIS and TRELLIS.2 variants in reconstruction quality and inference efficiency. For both models, visual alignment is evaluated on ISO3D and geometric accuracy on Toys4K. \textbf{Bold} indicates the best result.}
\label{tab:trellis1+2}
\centering
\small
\resizebox{0.75\linewidth}{!}{
\begin{tabular}{l|cccccc}
\toprule

\multirow{2}{*}{\textbf{Method}}
&
\multicolumn{1}{c}{\textbf{Visual}}
&
\multicolumn{3}{c}{\textbf{Geometry}}
&
\multicolumn{2}{c}{\textbf{Acceleration}}
\\

\cmidrule(lr){2-2}
\cmidrule(lr){3-5}
\cmidrule(lr){6-7}

&
\makecell{Uni3D$_{\mathbf{\textcolor{red}{\uparrow}}}$}
&
CD$_{\mathbf{\textcolor{red}{\downarrow}}}$
&
$F_1@0.05$$_{\mathbf{\textcolor{red}{\uparrow}}}$
&
vIoU$_{\mathbf{\textcolor{red}{\uparrow}}}$
&
\makecell{Time(s)$_{\mathbf{\textcolor{red}{\downarrow}}}$}
&
Mem.(GB)$_{\mathbf{\textcolor{red}{\downarrow}}}$
\\

\midrule

\rowcolor{gray!10}
\multicolumn{7}{c}{
TRELLIS-1.2B
\quad (Res.=$512^3$ Image to 3D Reconstruction)
}
\\
\midrule

TRELLIS\cite{trellis}
& 0.370
& 0.023
& 88.82
& 0.625
& 7.68(1.00$\times$)
& 10.38
\\
\midrule

+ToCa\cite{zou2024toca}
& 0.351
& 0.027
& 86.43
& 0.577
& 6.34(1.21$\times$)
& 10.05
\\

Fast3Dcache\cite{yang2025fast3dcache}
& \underline{0.358}
& 0.027
& 85.49
& 0.546
& 7.91(0.97$\times$)
& 10.52
\\

+Flash3D\cite{chen2025flash3d}
& 0.325
& 0.026
& 86.32
& 0.599
& 6.71(1.14$\times$)
& 10.87
\\

+STA\cite{zhang2025fastSTA}
& 0.348
& 0.026
& 86.12
& \textbf{0.603}
& 7.52(1.02$\times$)
& 10.87
\\

+DiCache\cite{dicache}
& 0.345
& 0.026
& 85.29
& 0.572
& 5.05(1.52$\times$)
& 10.45
\\

+TeaCache\cite{teacache}
& 0.349
& 0.026
& 86.11
& 0.581
& 4.60(1.67$\times$)
& 10.42
\\

+TaylorSeer\cite{taylorseer}
& 0.351
& 0.027
& 86.21
& 0.565
& 4.65(1.65$\times$)
& 10.40
\\

Fast-TRELLIS\cite{feng2026fast}
& 0.354
& \textbf{0.024}
& \underline{86.87}
& 0.588
& \underline{3.40(2.26$\times$)}
& \underline{9.97}
\\

\rowcolor{mycolor!30}
\textbf{Ours}
& \textbf{0.363}
& \underline{0.025}
& \textbf{87.40}
& \underline{0.600}
& \textbf{2.88(2.67$\times$)}
& \textbf{9.75}
\\

\midrule


\rowcolor{gray!10}
\multicolumn{7}{c}{
TRELLIS.2-4B
\quad (Res.=$1024^3$ Image to 3D Reconstruction)
}
\\
\midrule

TRELLIS.2\cite{trellis-s2}
& 0.376
& 0.032
& 82.80
& 0.561
& 48.40(1.00$\times$)
& 35.34
\\
\midrule

+ToCa\cite{zou2024toca}
& 0.361
& 0.035
& 80.79
& 0.365
& 44.10(1.10$\times$)
& 35.01
\\

+Fast3Dcache\cite{yang2025fast3dcache}
& 0.370
& 0.035
& 81.22
& 0.401
& 50.94(0.95$\times$)
& \underline{34.81}
\\

+Flash3D\cite{chen2025flash3d}
& 0.326
& 0.033
& 80.78
& \underline{0.507}
& 38.72(1.25$\times$)
& 35.84
\\

+STA\cite{zhang2025fastSTA}
& 0.358
& 0.033
& 80.68
& 0.502
& 44.81(1.08$\times$)
& 35.84
\\

+DiCache\cite{dicache}
& 0.372
& \underline{0.032}
& 80.67
& 0.416
& 31.80(1.52$\times$)
& 35.80
\\

+TeaCache\cite{teacache}
& \underline{0.373}
& 0.033
& 81.12
& 0.431
& 30.44(1.59$\times$)
& 35.56
\\

+TaylorSeer\cite{taylorseer}
& 0.369
& 0.033
& 80.72
& 0.439
& 29.80(1.62$\times$)
& 35.60
\\

Fast-TRELLIS.2\cite{feng2026fast}
& \underline{0.373}
& 0.033
& \underline{81.89}
& 0.466
& \underline{28.10(1.72$\times$)}
& 35.69
\\

\rowcolor{mycolor!30}
\textbf{Ours}
& \textbf{0.375}
& \textbf{0.031}
& \textbf{83.46}
& \textbf{0.569}
& \textbf{23.26(2.08$\times$)}
& \textbf{34.10}
\\

\bottomrule
\end{tabular}
}
\end{table*}

\begin{figure*}[t]
    \centering
    \includegraphics[width=1.0\linewidth]{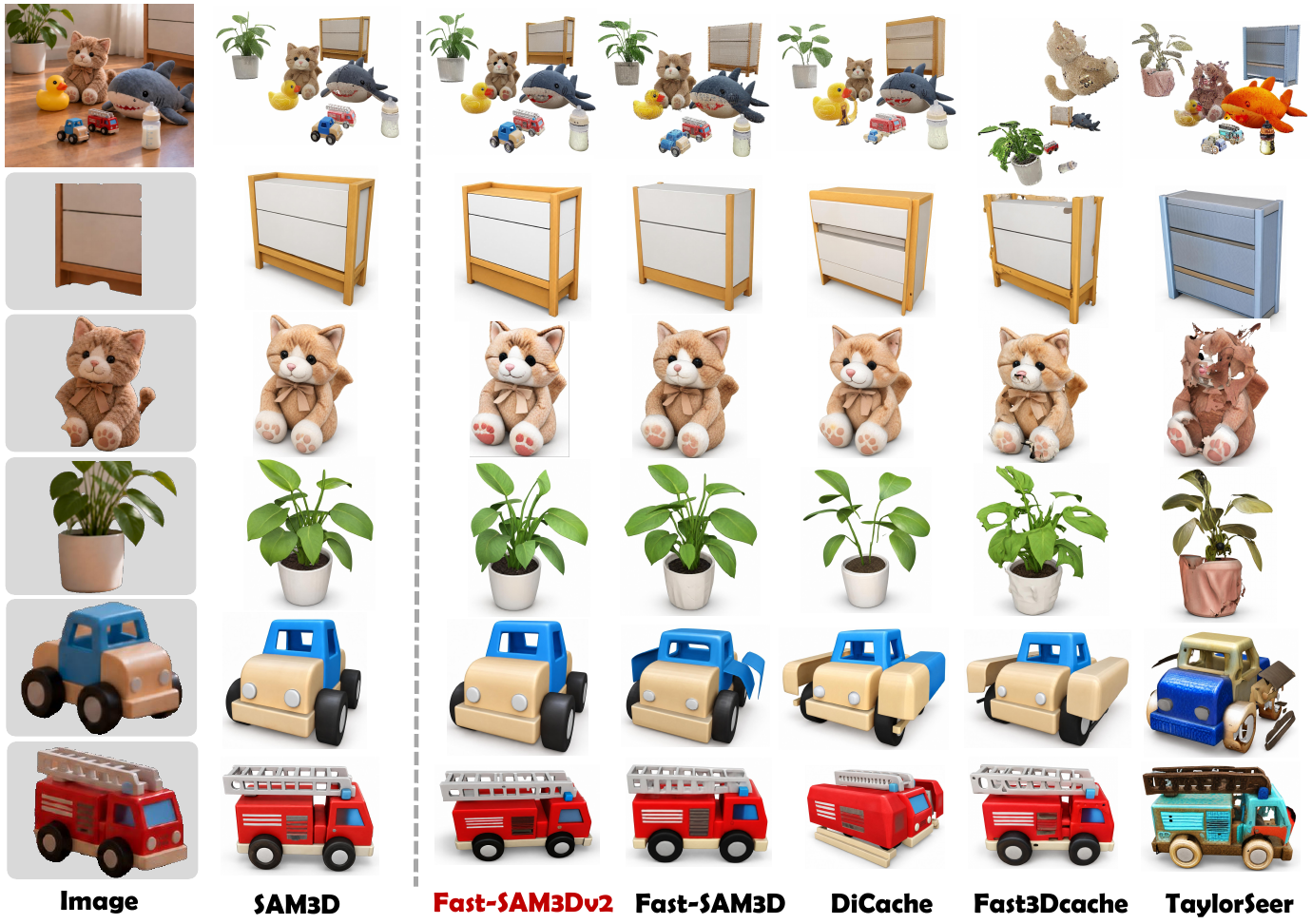}
\caption{\textbf{Qualitative comparison of Fast-SAM3Dv2 with other acceleration methods on SAM3D.} Across multi-object scenes and individual objects, Fast-SAM3Dv2 produces results closer to the original SAM3D reconstructions, preserving object geometry, appearance, and spatial layout.}
\label{fig:compare}
\end{figure*}

\subsection{Experimental and Evaluation Settings}
\textbf{Acceleration Settings.}
Following Fast-SAM3D~\cite{feng2026fast}, we use 25 denoising steps and two warm-up steps in both SSG and SLaT.
The shared baseline retains modality-aware SSG caching, adaptive SLaT step caching (threshold $1.5$), and spectral-aware mesh token aggregation, with token carving disabled.
TS-Cache replaces SSG cache prediction and scheduling while preserving modality-specific structure/layout handling and layout anchoring.
ERDE damps cached predictions in both stages, while SRB-Attn applies sparse self-attention in SLaT without dropping tokens.
We set $\tau_{\max}=0.20$, $\beta=0.5$, and $\ell_p=1$ for TS-Cache, and $S=(1,2,1)$ for SRB-Attn.
The default block size is 128 tokens after SLaT downsampling.
All experimental results are averaged over five random seeds, unless otherwise specified, settings are fixed as above or follow Fast-SAM3D.

\textbf{Benchmarks and Evaluation Metrics.}
Following the evaluation protocol of Fast-SAM3D~\cite{feng2026fast}, we assess visual alignment on ISO3D~\cite{ebert20253dISO} using the Uni3D cross-modal similarity score~\cite{zhou2023uni3d}.
We evaluate geometric accuracy on Toys4K~\cite{StojanovToys4K} using Chamfer Distance (CD), F-score ($F_1@0.05$), and Volumetric IoU (vIoU), following established reconstruction protocols~\cite{li2024craftsman3d,wang2025vggt}.
For spatial layout, we evaluate on Aria Digital Twin (ADT)~\cite{pan2023ADT} using three-dimensional Intersection over Union (3D-IoU) and Iterative Closest Point rotation error (ICP-rot).
We additionally evaluate on SAM3D-Artist-Objects (SA-3DAO)~\cite{sam3d} to assess generalization to outdoor scenes, reporting the 3D-IoU and ICP-rot together with the Average Distance with Symmetry (ADD-S@0.1).

\textbf{Compared Models and Methods.}
We compare Fast-SAM3Dv2 with the original SAM3D~\cite{sam3d} and our conference version Fast-SAM3D~\cite{feng2026fast}, and extend the comparison to MV-SAM3D~\cite{mvsam3d} (Fast-MVSAM3D), TRELLIS~\cite{trellis} (Fast-TRELLIS), and TRELLIS.2~\cite{trellis-s2} (Fast-TRELLIS.2).
Additional baselines fall into three categories.
(1) \textit{Step Caching:} TeaCache~\cite{teacache}, TaylorSeer~\cite{taylorseer}, DiCache~\cite{dicache}, and EasyCache~\cite{easycache}.
(2) \textit{Token Cache:} ToCa~\cite{zou2024toca} and Fast3Dcache~\cite{yang2025fast3dcache}.
(3) \textit{Sparse Attention:} Flash3D~\cite{chen2025flash3d}, developed for efficient 3D attention, and Sliding Tile Attention (STA)~\cite{zhang2025fastSTA}, developed for video generation.
All acceleration methods are adapted and evaluated under matched inference settings without retraining.
\subsection{Quantitative Comparison}

\textbf{Main Results on SAM3D.}
Table~\ref{tab:main} shows that Fast-SAM3Dv2 improves upon Fast-SAM3D~\cite{feng2026fast} in both reconstruction quality and inference efficiency.
Scene speedup increases ($2.01\times \rightarrow 2.11\times$), while object speedup improves ($2.67\times \rightarrow 3.08\times$).
These efficiency gains accompany improvements in visual alignment and geometric accuracy, including Uni3D ($0.342 \rightarrow 0.358$) and $F_1@0.05$ ($91.06 \rightarrow 91.50$).
Notably, the F-score gap to unaccelerated SAM3D narrows to only 0.02 points, indicating closely preserved geometric fidelity.
Spatial layout also improves, with higher 3D-IoU ($0.375 \rightarrow 0.397$), lower rotation error, and better ADD-S@0.1, suggesting more accurate object placement and orientation.
Together, these results demonstrate improved reconstruction quality alongside lower inference costs.

\textbf{Generalization to MV-SAM3D.}
For MV-SAM3D, we evaluate geometric reconstruction on multi-view Toys4K data and spatial layout on multi-view ADT data.
Table~\ref{tab:mv_sam3d} shows that Fast-SAM3Dv2 improves upon Fast-MVSAM3D in both efficiency and reconstruction quality, increasing inference speedup ($2.69\times \rightarrow 2.80\times$).
Geometric accuracy also improves, with higher $F_1@0.05$ ($95.62 \rightarrow 96.18$), slightly exceeding the unaccelerated model.
The gains in 3D-IoU ($0.388 \rightarrow 0.416$) and ICP-rot ($19.06 \rightarrow 18.33$) indicate more accurate object placement and orientation.
Together with improved visual alignment and volumetric overlap, these results demonstrate that the proposed mechanisms remain effective under multi-view conditioning.

\textbf{Generalization to TRELLIS and TRELLIS.2.}
We further evaluate Fast-SAM3Dv2 on TRELLIS and TRELLIS.2, which use different 3D representations.
As neither framework generates explicit spatial layout, we assess visual alignment and geometric reconstruction without layout metrics.
Table~\ref{tab:trellis1+2} shows consistent improvements over their Fast-SAM3D adaptations.
For TRELLIS, inference time decreases ($3.40 \rightarrow 2.88$\,s), accompanied by improved $F_1@0.05$ ($86.87 \rightarrow 87.40$).
For TRELLIS.2, inference time also decreases ($28.10 \rightarrow 23.26$\,s), while vIoU improves substantially ($0.466 \rightarrow 0.569$).
The resulting speedups over the original models are $2.67\times$ and $2.08\times$, respectively.
These concurrent gains in efficiency and reconstruction quality support the applicability of Fast-SAM3Dv2 across different representations and model architectures.

Overall, Fast-SAM3Dv2 achieves state-of-the-art quality and efficiency across multiple benchmarks and 3D generation models. Its consistent gains over competing acceleration methods demonstrate that the proposed approach generalizes across datasets and model architectures.

\subsection{Visual Comparison}
\begin{figure*}[t]
    \centering
    \includegraphics[width=1.0\linewidth]{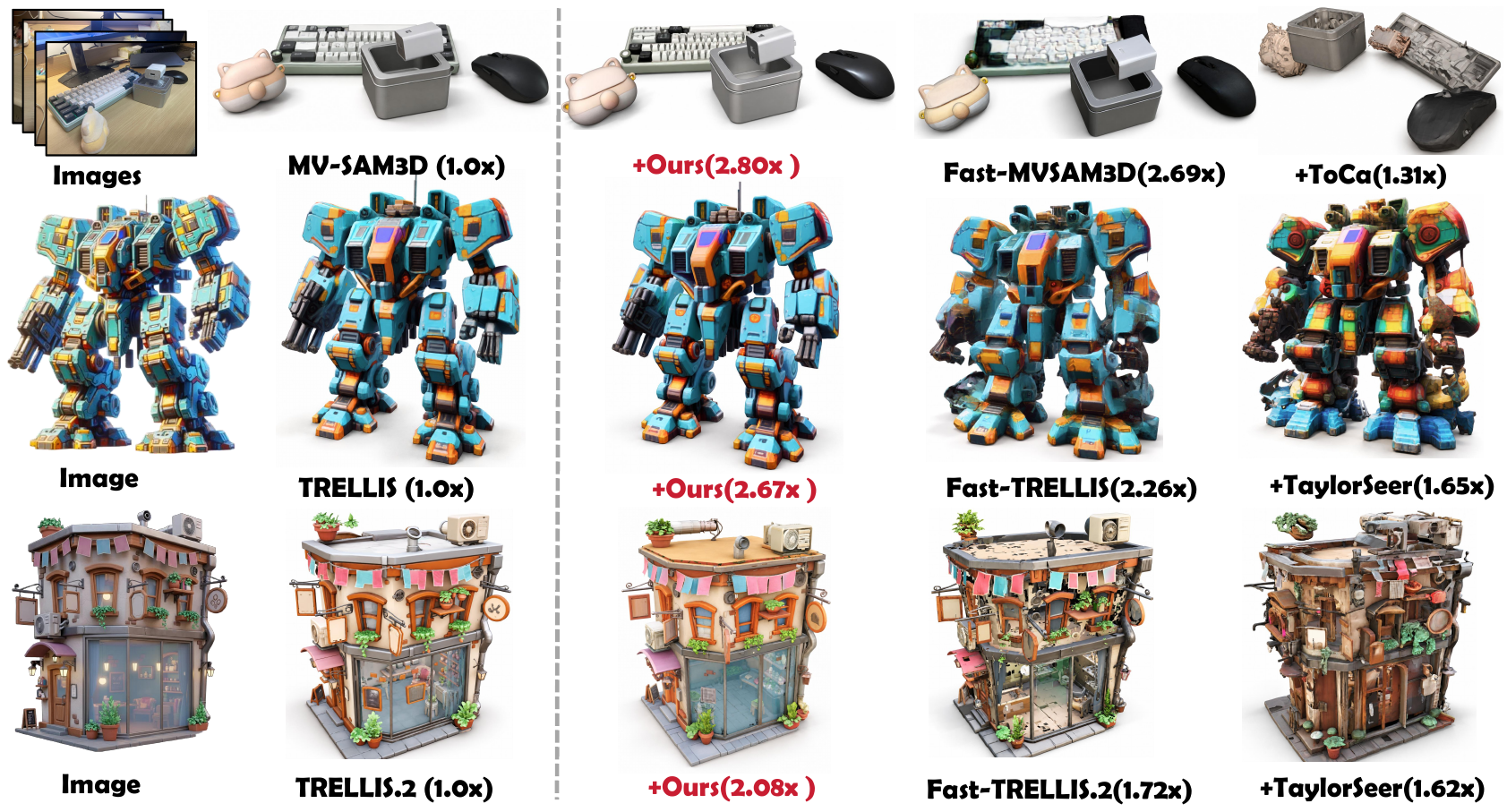}
\caption{\textbf{Qualitative comparison with other acceleration methods after adapting Fast-SAM3Dv2 to MV-SAM3D, TRELLIS, and TRELLIS.2.}}
\label{fig:other_models}
\end{figure*}

Figures~\ref{fig:compare} and~\ref{fig:other_models} present qualitative comparisons on SAM3D, MV-SAM3D, TRELLIS, and TRELLIS.2.
On SAM3D, several competing acceleration methods introduce visible artifacts, such as detached components, distorted shapes, and changes in object placement.
The previous Fast-SAM3D generally preserves the overall structure, but some local geometry and surface details still differ from the unaccelerated result.
Fast-SAM3Dv2 produces reconstructions closer to SAM3D, with more coherent object boundaries, better preserved details, and more stable spatial layouts.
A similar pattern appears across the other three frameworks: competing methods may produce fragmented geometry, incomplete structures, or noticeable appearance changes, whereas Fast-SAM3Dv2 retains the main shape and local details of the corresponding unaccelerated outputs.
These visual comparisons support the quantitative results, showing that the acceleration gains extend across different models without substantially compromising reconstruction fidelity.

\subsection{Ablation Study}

\textbf{Evaluation Protocol.}
In all ablation studies, Uni3D is evaluated on ISO3D, while geometric accuracy (CD and $F_1@0.01$) and spatial layout (3D-IoU and ADD-S@0.1) are evaluated on SA-3DAO.

\begin{table}[t]
\caption{Ablation study of TS-Cache, ERDE, and SRB-Attn in Fast-SAM3Dv2.}
\label{tab:ab_componet}
\centering
\small
\resizebox{\columnwidth}{!}{












\begin{tabular}{ccc|cccc}
\toprule

\multicolumn{3}{c}{\textbf{Method}}
&
\multirow{2}{*}{Uni3D$_{\mathbf{\red{\uparrow}}}$}
&
\multirow{2}{*}{$F_1@0.01_{\mathbf{\red{\uparrow}}}$}
&
\multirow{2}{*}{\makecell{ADD-S\\@0.1$_{\mathbf{\red{\uparrow}}}$}}
&
\multirow{2}{*}{\makecell{Scene\\Time(s)$_{\mathbf{\red{\downarrow}}}$}}
\\

\cmidrule(lr){1-3}

TS-Cache & ERDE & SRB-Attn & & & & \\

\midrule

\textcolor{red}{\ding{55}} & \textcolor{red}{\ding{55}} & \textcolor{red}{\ding{55}} & 0.369  &18.43  &0.688  & 462.3 \\
\midrule

\textcolor{green}{\ding{51}} & \textcolor{red}{\ding{55}} & \textcolor{red}{\ding{55}} & 0.354 & 17.04 & 0.658 &281.7  \\
\textcolor{red}{\ding{55}} & \textcolor{green}{\ding{51}} & \textcolor{red}{\ding{55}} & 0.348 &17.35 &0.658 &337.5 \\

\textcolor{red}{\ding{55}} & \textcolor{red}{\ding{55}} & \textcolor{green}{\ding{51}} & 0.341 &17.22 &0.652 & 300.3\\

\textcolor{green}{\ding{51}} & \textcolor{green}{\ding{51}} & \textcolor{red}{\ding{55}} &0.360 & 17.44& 0.668& 241.9 \\

\textcolor{green}{\ding{51}} & \textcolor{red}{\ding{55}} & \textcolor{green}{\ding{51}} & 0.352 &16.77  &0.652  & 218.4\\

\textcolor{red}{\ding{55}} & \textcolor{green}{\ding{51}} & \textcolor{green}{\ding{51}} & 0.361 & 17.76 & 0.670 & 298.9 \\

\rowcolor{mycolor!30}
\textcolor{green}{\ding{51}} & \textcolor{green}{\ding{51}} & \textcolor{green}{\ding{51}} &  0.358 &17.44 & 0.668 &218.8 \\

\bottomrule
\end{tabular}
}
\end{table}

\textbf{Component Study.}
Table~\ref{tab:ab_componet} reports original SAM3D as a reference and evaluates the three proposed components on the shared Fast-SAM3D baseline specified in Acceleration Settings.
Adding ERDE to TS-Cache reduces scene inference time from 281.7\,s to 241.9\,s while improving Uni3D ($0.354 \rightarrow 0.360$), $F_1@0.01$ ($17.04 \rightarrow 17.44$), and ADD-S@0.1 ($0.658 \rightarrow 0.668$).
Further enabling SRB-Attn reduces inference time to 218.8\,s while maintaining $F_1@0.01$ and ADD-S@0.1, with a small decrease in Uni3D ($0.360 \rightarrow 0.358$).
The combination of ERDE and SRB-Attn achieves the highest quality among accelerated variants, whereas the complete configuration reduces its latency from 298.9\,s to 218.8\,s with some loss in reconstruction quality.
Compared with TS-Cache and SRB-Attn alone, adding ERDE improves $F_1@0.01$ ($16.77 \rightarrow 17.44$) and ADD-S@0.1 ($0.652 \rightarrow 0.668$) with only 0.4\,s of additional latency.
Overall, the complete configuration achieves a $2.11\times$ speedup over original SAM3D ($462.3 \rightarrow 218.8$\,s), providing a favorable balance between inference efficiency and reconstruction quality.

\begin{table}[t]
\caption{Ablation study of timestep-dependent thresholding (TDT) and occupancy-feedback calibration (OFC) in TS-Cache.}
\label{tab:ab_cache}
\centering
\small
\resizebox{0.85\columnwidth}{!}{
\begin{tabular}{cc|ccc}
\toprule

\multicolumn{2}{c|}{\textbf{Method}}
&
\multirow{2}{*}{CD$_{\mathbf{\red{\downarrow}}}$}
&
\multirow{2}{*}{$F_1@0.01_{\mathbf{\red{\uparrow}}}$}
&
\multirow{2}{*}{\makecell{ADD-S\\@0.1$_{\mathbf{\red{\uparrow}}}$}}
\\

\cmidrule(lr){1-2}

TDT
&
OFC
&
&
&
\\

\midrule

\textcolor{red}{\ding{55}}
&
\textcolor{red}{\ding{55}}
& 0.081
& 15.85
& 0.581
\\

\textcolor{green}{\ding{51}}
&
\textcolor{red}{\ding{55}}
& 0.080
& 16.97
& 0.634
\\

\textcolor{red}{\ding{55}}
&
\textcolor{green}{\ding{51}}
& 0.078
& 16.62
& 0.624
\\

\rowcolor{mycolor!30}
\textcolor{green}{\ding{51}}
&
\textcolor{green}{\ding{51}}
& \textbf{0.076}
& \textbf{17.44}
& \textbf{0.668}
\\

\bottomrule

\end{tabular}
}
\end{table}

\begin{table}[t]
\caption{Effect of the maximum cache threshold $\tau_{\max}$.}
\label{tab:ab_threshold}
\centering
\small
\resizebox{\columnwidth}{!}{
\begin{tabular}{c|ccccc}
\toprule

\textbf{$\tau_{\max}$}
&
CD$_{\mathbf{\red{\downarrow}}}$
&
$F_1@0.01_{\mathbf{\red{\uparrow}}}$
&
\multirow{1}{*}{\makecell{3D-IoU$_{\mathbf{\red{\uparrow}}}$}}
&
ADD-S@0.1$_{\mathbf{\red{\uparrow}}}$
&
\multirow{1}{*}{\makecell{Times (s)$_{\mathbf{\red{\downarrow}}}$}}
\\

\midrule

0.15
&
0.077
&
\textbf{17.71}
&
0.391
&
0.664
&
10.51
\\

\rowcolor{mycolor!30}
\textbf{0.20}
&
\textbf{0.076}
&
17.44
&
\textbf{0.397}
&
\textbf{0.668}
&
10.10
\\

0.25
&
0.080
&
16.92
&
0.372
&
0.602
&
\textbf{9.78}
\\

\bottomrule
\end{tabular}
}
\end{table}

\textbf{Detailed Study of TS-Cache.}
Table~\ref{tab:ab_cache} examines \textit{Timestep-Dependent Threshold} (TDT) and \textit{Occupancy-Feedback Calibration} (OFC).
Compared with disabling both mechanisms, TDT improves $F_1@0.01$ ($15.85 \rightarrow 16.97$) and ADD-S@0.1 ($0.581 \rightarrow 0.634$).
OFC alone also improves geometric accuracy and ADD-S@0.1, while achieving a lower CD than TDT alone ($0.080 \rightarrow 0.078$).
Combining both mechanisms yields the best results across all reported metrics.
In particular, adding OFC to TDT further improves $F_1@0.01$ ($16.97 \rightarrow 17.44$) and ADD-S@0.1 ($0.634 \rightarrow 0.668$), supporting the benefit of occupancy feedback beyond timestep-dependent scheduling.
Table~\ref{tab:ab_threshold} further shows the trade-off controlled by $\tau_{\max}$.
Larger thresholds reduce inference time but can compromise reconstruction quality.
Increasing $\tau_{\max}$ from 0.20 to 0.25 reduces inference time from 10.10\,s to 9.78\,s, but lowers $F_1@0.01$ ($17.44 \rightarrow 16.92$) and ADD-S@0.1 ($0.668 \rightarrow 0.602$).
We therefore select $\tau_{\max}=0.20$ to balance efficiency and fidelity.
SSD decoding takes 0.02\,s, approximately 12.2\% of the average SSG step latency (Table~\ref{tab:parameters}), and runs only at full-computation anchors.
\begin{table}[t]
\caption{Ablation study of extrapolation strategies and evolution-risk estimation in ERDE.}
\label{tab:ab_extra}
\centering
\small
\resizebox{\columnwidth}{!}{
\begin{tabular}{c|cccc}
\toprule

\textbf{Method}
&
CD$_{\mathbf{\red{\downarrow}}}$
&
$F_1@0.01_{\mathbf{\red{\uparrow}}}$
&
3D-IoU$_{\mathbf{\red{\uparrow}}}$
&
ADD-S@0.1$_{\mathbf{\red{\uparrow}}}$
\\

\midrule
\rowcolor{gray!10}
\multicolumn{5}{c}{
Extrapolation Analysis
}
\\
\midrule

Reuse($\lambda=0$)
& \textbf{0.075}
& 17.22
& 0.373
& 0.657
\\

Naive Extra.($\lambda=1$)
& 0.077
& 16.34
& 0.379
& 0.634
\\

Fixed Damp.($\lambda=0.5$)
& 0.076
& 16.91
& 0.376
& 0.666
\\

\rowcolor{mycolor!30}
\textbf{ERDE (Ours)}
& 0.076
& \textbf{17.44}
& \textbf{0.397}
& \textbf{0.668}
\\
\midrule
\rowcolor{gray!10}
\multicolumn{5}{c}{
Risk Estimation Analysis
}
\\
\midrule
$R = 0 $
& 0.077
& 16.34
& 0.379
& 0.634
\\

$R = m+c $
& 0.076
& 17.24
& 0.382
& 0.654
\\

$R = hm $
& 0.076
& 16.93
& 0.383
& 0.651
\\

$R = h^2c $
& 0.076
& 17.10
& 0.387
& 0.662
\\

\rowcolor{mycolor!30}
\textbf{ERDE (Ours)}
& \textbf{0.076}
& \textbf{17.44}
& \textbf{0.397}
& \textbf{0.668}
\\

\bottomrule
\end{tabular}
}
\end{table}

\textbf{Detailed Study of ERDE.}
Table~\ref{tab:ab_extra} compares extrapolation strategies and evolution-risk formulations.
Direct cache reuse limits trajectory updates, while naive extrapolation improves 3D-IoU at the expense of F-score and ADD-S@0.1.
Fixed damping recovers some reconstruction quality but provides limited layout improvement.
By adapting damping to the estimated evolution risk, ERDE improves 3D-IoU over naive extrapolation ($0.379 \rightarrow 0.397$) while recovering F-score and ADD-S@0.1.
The risk ablation shows that evolution variation and trajectory curvature each improve upon undamped extrapolation.
Their horizon-weighted combination achieves the strongest F-score and layout results, supporting the joint consideration of trajectory instability and extrapolation distance.

\begin{table}[t]
\caption{Ablation study of attention scope and block allocation in SRB-Attn.}
\label{tab:ab_srb}
\centering
\small
\resizebox{\columnwidth}{!}{
\begin{tabular}{c|cccc}
\toprule

\textbf{Method}
&
CD$_{\mathbf{\red{\downarrow}}}$
&
$F_1@0.01_{\mathbf{\red{\uparrow}}}$
&
3D-IoU$_{\mathbf{\red{\uparrow}}}$
&
ADD-S@0.1$_{\mathbf{\red{\uparrow}}}$
\\

\midrule
\rowcolor{gray!10}
\multicolumn{5}{c}{Attention Scope}\\
\midrule

Dense-Attn.
& 0.074
& 17.44
& 0.399
& 0.668
\\
\midrule

Only Self
& 0.077
& 16.91
& 0.376
& 0.666
\\

Self+Local
& 0.077
& 17.28
& 0.375
& 0.667
\\

Self+Local+Top-1
& 0.077
& 17.34
& 0.387
& 0.667
\\

\rowcolor{mycolor!30}
\textbf{SRB-Attn (Ours)}
& \textbf{0.076}
& \textbf{17.44}
& \textbf{0.397}
& \textbf{0.668}
\\

\midrule
\rowcolor{gray!10}
\multicolumn{5}{c}{Block Counts: $S=(n_{\mathrm{self}},n_{\mathrm{loc}},n_{\mathrm{glob}})$}\\
\midrule

$S=(1,0,1)$
& 0.076
& 17.10
& 0.377
& 0.657
\\

$S=(1,1,1)$
& 0.076
& 17.35
& 0.378
& 0.661
\\

\textbf{$S=(1,1,2)$}
& 0.077
& 17.44
& 0.387
& 0.664
\\

\rowcolor{mycolor!30}
\textbf{$S=(1,2,1)$}
& \textbf{0.076}
& \textbf{17.44}
& \textbf{0.397}
& \textbf{0.668}
\\

\bottomrule
\end{tabular}
}
\end{table}

\begin{table}[h!]
\caption{Comparison of sparsity ratios, reconstruction quality, and SLaT inference latency across acceleration methods.}
\label{tab:sparse}
\centering
\small
\resizebox{0.9\linewidth}{!}{
\begin{tabular}{l|cccc}
\toprule

Method
&
\makecell{Uni3D$_{\mathbf{\red{\uparrow}}}$}
&
\makecell{$F_1@0.05_{\mathbf{\red{\uparrow}}}$}
&
\makecell{SLaT(s)$_{\mathbf{\red{\downarrow}}}$}
&
\makecell{Skip Ratio(\%)$_{\mathbf{\red{\uparrow}}}$}
\\

\midrule

SAM3D
& 0.369
& 91.52
& 9.72
& --
\\

\midrule

+ToCa
& 0.357
& 89.22
& 8.04
& 80.0
\\

+Flash3D
& 0.322
& 90.48
& 9.06
& \textbf{90.7}
\\

+STA
& 0.344
& 90.33
& 10.23
& 84.1
\\

Fast-SAM3D
& 0.342
& 91.06
& 8.85
& 20.0
\\

\rowcolor{mycolor!30}
Fast-SAM3Dv2
& \textbf{0.358}
& \textbf{91.50}
& \textbf{7.74}
& 77.2
\\

\bottomrule
\end{tabular}
}
\end{table}

\textbf{Detailed Study of SRB-Attn.}
Table~\ref{tab:ab_srb} examines attention scope and block allocation.
Self-only attention reduces geometric accuracy, while adding local and global connections progressively improves $F_1@0.01$ from 16.91 to 17.28 and 17.34, respectively.
Replacing top-ranked global selection with probabilistic routing further improves $F_1@0.01$ ($17.34 \rightarrow 17.44$), 3D-IoU ($0.387 \rightarrow 0.397$), and ADD-S@0.1 ($0.667 \rightarrow 0.668$).
SRB-Attn matches dense attention in $F_1@0.01$ and ADD-S@0.1, with small differences in CD ($0.074 \rightarrow 0.076$) and 3D-IoU ($0.399 \rightarrow 0.397$).
These results support the benefit of diversifying global connections across layers while retaining reconstruction fidelity.
Table~\ref{tab:sparse} further shows that Fast-SAM3Dv2 achieves the highest Uni3D and $F_1@0.05$ among accelerated variants, together with the lowest SLaT latency of 7.74\,s.
Compared with Flash3D and STA, it achieves better quality and lower latency despite a lower reported skip ratio.
These comparisons highlight the importance of selective routing and efficient sparse execution.

\begin{table}[h!]
\caption{Comparison of overall and stage-wise peak GPU memory with other methods.}
\label{tab:memory}
\centering
\large
\resizebox{1.0\linewidth}{!}{
\begin{tabular}{l|cccc}
\toprule

Method
&
\makecell{Overall\\Peak (GB)${\mathbf{\red{\downarrow}}}$}
&
\makecell{SSG\\Peak (GB)${\mathbf{\red{\downarrow}}}$}
&
\makecell{SLaT\\Peak (GB)${\mathbf{\red{\downarrow}}}$}
&
\makecell{Mesh\\Peak (GB)${\mathbf{\red{\downarrow}}}$}
\\

\midrule

SAM3D
&
19.07
&
13.38
&
13.83
&
19.07
\\
\midrule

+ToCa
&
19.71 ($+0.64$)
&
15.97 ($+2.59$)
&
15.39 ($+1.56$)
&
19.71 ($+0.64$)
\\

+Flash3D
&19.23 ($+0.16$)
&14.26 ($+0.88$)
&14.06 ($+0.23$)
&19.23 ($+0.16$)
\\

+STA
&19.24 ($+0.17$)
&14.27 ($+0.89$)
&14.08 ($+0.25$)
&19.24 ($+0.17$)
\\

+TeaCache
&
18.08 ($-0.99$)
&
13.66 ($+0.28$)
&
13.33 ($-0.50$)
&
18.08 ($-0.99$)
\\

Fast-SAM3D
&
17.89 ($-1.18$)
&
13.39 ($+0.01$)
&
13.43 ($-0.40$)
&
17.89 ($-1.18$)
\\

\rowcolor{mycolor!30}
Fast-SAM3Dv2
&
\textbf{17.63 ($-1.44$)}
&
\textbf{13.26 ($-0.12$)}
&
\textbf{13.22 ($-0.61$)}
&
\textbf{17.63 ($-1.44$)}
\\

\bottomrule
\end{tabular}
}
\end{table}
\subsection{GPU Memory Consumption}

Table~\ref{tab:memory} compares overall and stage-wise peak GPU memory across acceleration methods.
Fast-SAM3Dv2 achieves the lowest overall peak memory, reducing usage relative to SAM3D ($19.07 \rightarrow 17.63$\,GB) and further improving upon Fast-SAM3D.
In contrast, ToCa, Flash3D, and STA increase overall memory consumption, indicating that computation reduction does not necessarily translate into memory savings.

The stage-wise results show that Fast-SAM3Dv2 also achieves the lowest peak memory during structure generation and sparse latent refinement, at 13.26\,GB and 13.22\,GB, respectively.
These results demonstrate that its acceleration gains are accompanied by reduced memory requirements in both generative stages.
However, the overall peak remains determined by mesh decoding, suggesting that further reductions in pipeline memory consumption require additional optimization of the decoding stage.

\section{Conclusion}

In this work, we present Fast-SAM3Dv2, a structure-sensitive risk-aware framework for training-free acceleration of end-to-end 3D generation. We show that reliable acceleration requires more than exploiting computational redundancy, as computation reduction can introduce geometry-sensitive risks throughout the generation process. To address this challenge, Fast-SAM3Dv2 jointly considers computation scheduling, trajectory prediction, and spatial interaction allocation under a unified risk-aware perspective. Extensive experiments demonstrate that our framework consistently improves inference efficiency while preserving high-fidelity 3D reconstruction. More broadly, this work highlights structure-sensitive risk modeling as an important principle for designing reliable and efficient acceleration methods for complex 3D generative systems.

\section{ACKNOWLEDGMENTS}
This work was supported by the National Natural Science Foundation of China under Grant Nos. 62676389, 62406312, 62476264, 62606510, the Youth Key Project of the Chinese Academy of Sciences under Grant No. GFQN-2026-34, and the Beijing Natural Science Foundation under Grant No. QG26011.

\bibliography{main}

@article{ho2020ddpm,
  title={Denoising diffusion probabilistic models},
  author={Ho, Jonathan and Jain, Ajay and Abbeel, Pieter},
  journal={Advances in neural information processing systems},
  volume={33},
  pages={6840--6851},
  year={2020}
}

@inproceedings{li2023qdiffusion,
  title={Q-diffusion: Quantizing diffusion models},
  author={Li, Xiuyu and Liu, Yijiang and Lian, Long and Yang, Huanrui and Dong, Zhen and Kang, Daniel and Zhang, Shanghang and Keutzer, Kurt},
  booktitle={Proceedings of the IEEE/CVF International Conference on Computer Vision},
  pages={17535--17545},
  year={2023}
}

@inproceedings{shang2023ptq4dm,
  title={Post-training quantization on diffusion models},
  author={Shang, Yuzhang and Yuan, Zhihang and Xie, Bin and Wu, Bingzhe and Yan, Yan},
  booktitle={Proceedings of the IEEE/CVF conference on computer vision and pattern recognition},
  pages={1972--1981},
  year={2023}
}

@article{song2020ddim,
  title={Denoising diffusion implicit models},
  author={Song, Jiaming and Meng, Chenlin and Ermon, Stefano},
  journal={arXiv preprint arXiv:2010.02502},
  year={2020}
}

@article{yang2023online,
  title={Online knowledge distillation via mutual contrastive learning for visual recognition},
  author={Yang, Chuanguang and An, Zhulin and Zhou, Helong and Zhuang, Fuzhen and Xu, Yongjun and Zhang, Qian},
  journal={IEEE Transactions on Pattern Analysis and Machine Intelligence},
  volume={45},
  number={8},
  pages={10212--10227},
  year={2023},
  publisher={IEEE}
}

@article{kahatapitiya2024adacache,
  title={Adaptive caching for faster video generation with diffusion transformers},
  author={Kahatapitiya, Kumara and Liu, Haozhe and He, Sen and Liu, Ding and Jia, Menglin and Zhang, Chenyang and Ryoo, Michael S and Xie, Tian},
  journal={arXiv preprint arXiv:2411.02397},
  year={2024}
}

@article{salimans2022progressivedistill,
  title={Progressive distillation for fast sampling of diffusion models},
  author={Salimans, Tim and Ho, Jonathan},
  journal={arXiv preprint arXiv:2202.00512},
  year={2022}
}

@inproceedings{ma2024deepcache,
  title={Deepcache: Accelerating diffusion models for free},
  author={Ma, Xinyin and Fang, Gongfan and Wang, Xinchao},
  booktitle={Proceedings of the IEEE/CVF conference on computer vision and pattern recognition},
  pages={15762--15772},
  year={2024}
}

@inproceedings{wang2025vggt,
  title={Vggt: Visual geometry grounded transformer},
  author={Wang, Jianyuan and Chen, Minghao and Karaev, Nikita and Vedaldi, Andrea and Rupprecht, Christian and Novotny, David},
  booktitle={Proceedings of the Computer Vision and Pattern Recognition Conference},
  pages={5294--5306},
  year={2025}
}

@inproceedings{wang2024dust3r,
  title={Dust3r: Geometric 3d vision made easy},
  author={Wang, Shuzhe and Leroy, Vincent and Cabon, Yohann and Chidlovskii, Boris and Revaud, Jerome},
  booktitle={Proceedings of the IEEE/CVF Conference on Computer Vision and Pattern Recognition},
  pages={20697--20709},
  year={2024}
}

@article{feng2025qvggt,
  title={Quantized Visual Geometry Grounded Transformer},
  author={Feng, Weilun and Qin, Haotong and Wu, Mingqiang and Yang, Chuanguang and Li, Yuqi and Li, Xiangqi and An, Zhulin and Huang, Libo and Zhang, Yulun and Magno, Michele and others},
  journal={arXiv preprint arXiv:2509.21302},
  year={2025}
}

@article{shen2025fastvggt,
  title={Fastvggt: Training-free acceleration of visual geometry transformer},
  author={Shen, You and Zhang, Zhipeng and Qu, Yansong and Cao, Liujuan},
  journal={arXiv preprint arXiv:2509.02560},
  year={2025}
}

@article{mildenhall2021nerf,
  title={Nerf: Representing scenes as neural radiance fields for view synthesis},
  author={Mildenhall, Ben and Srinivasan, Pratul P and Tancik, Matthew and Barron, Jonathan T and Ramamoorthi, Ravi and Ng, Ren},
  journal={Communications of the ACM},
  volume={65},
  number={1},
  pages={99--106},
  year={2021},
  publisher={ACM New York, NY, USA}
}

@inproceedings{worchel2022multi,
  title={Multi-view mesh reconstruction with neural deferred shading},
  author={Worchel, Markus and Diaz, Rodrigo and Hu, Weiwen and Schreer, Oliver and Feldmann, Ingo and Eisert, Peter},
  booktitle={Proceedings of the IEEE/CVF Conference on Computer Vision and Pattern Recognition},
  pages={6187--6197},
  year={2022}
}

@inproceedings{yang2025fast3r,
  title={Fast3r: Towards 3d reconstruction of 1000+ images in one forward pass},
  author={Yang, Jianing and Sax, Alexander and Liang, Kevin J and Henaff, Mikael and Tang, Hao and Cao, Ang and Chai, Joyce and Meier, Franziska and Feiszli, Matt},
  booktitle={Proceedings of the Computer Vision and Pattern Recognition Conference},
  pages={21924--21935},
  year={2025}
}

@article{wu2024direct3d,
  title={Direct3d: Scalable image-to-3d generation via 3d latent diffusion transformer},
  author={Wu, Shuang and Lin, Youtian and Zhang, Feihu and Zeng, Yifei and Xu, Jingxi and Torr, Philip and Cao, Xun and Yao, Yao},
  journal={Advances in Neural Information Processing Systems},
  volume={37},
  pages={121859--121881},
  year={2024}
}

@article{wu2025direct3d,
  title={Direct3d-s2: Gigascale 3d generation made easy with spatial sparse attention},
  author={Wu, Shuang and Lin, Youtian and Zhang, Feihu and Zeng, Yifei and Yang, Yikang and Bao, Yajie and Qian, Jiachen and Zhu, Siyu and Cao, Xun and Torr, Philip and others},
  journal={arXiv preprint arXiv:2505.17412},
  year={2025}
}

@inproceedings{trellis,
  title={Structured 3d latents for scalable and versatile 3d generation},
  author={Xiang, Jianfeng and Lv, Zelong and Xu, Sicheng and Deng, Yu and Wang, Ruicheng and Zhang, Bowen and Chen, Dong and Tong, Xin and Yang, Jiaolong},
  booktitle={Proceedings of the Computer Vision and Pattern Recognition Conference},
  pages={21469--21480},
  year={2025}
}

@article{trellis-s2,
  title={Native and Compact Structured Latents for 3D Generation},
  author={Xiang, Jianfeng and Chen, Xiaoxue and Xu, Sicheng and Wang, Ruicheng and Lv, Zelong and Deng, Yu and Zhu, Hongyuan and Dong, Yue and Zhao, Hao and Yuan, Nicholas Jing and others},
  journal={arXiv preprint arXiv:2512.14692},
  year={2025}
}

@article{li2024craftsman3d,
  title={Craftsman3d: High-fidelity mesh generation with 3d native generation and interactive geometry refiner},
  author={Li, Weiyu and Liu, Jiarui and Yan, Hongyu and Chen, Rui and Liang, Yixun and Chen, Xuelin and Tan, Ping and Long, Xiaoxiao},
  journal={arXiv preprint arXiv:2405.14979},
  year={2024}
}

@article{hunyuan3d2025hunyuan3d,
  title={Hunyuan3D 2.1: From Images to High-Fidelity 3D Assets with Production-Ready PBR Material},
  author={Hunyuan3D, Team and Yang, Shuhui and Yang, Mingxin and Feng, Yifei and Huang, Xin and Zhang, Sheng and He, Zebin and Luo, Di and Liu, Haolin and Zhao, Yunfei and others},
  journal={arXiv preprint arXiv:2506.15442},
  year={2025}
}

@article{song2023consistency,
  title={Consistency models},
  author={Song, Yang and Dhariwal, Prafulla and Chen, Mark and Sutskever, Ilya},
  journal={arXiv preprint arXiv:2303.01469},
  year={2023}
}

@article{lu2022dpm,
  title={Dpm-solver: A fast ode solver for diffusion probabilistic model sampling in around 10 steps},
  author={Lu, Cheng and Zhou, Yuhao and Bao, Fan and Chen, Jianfei and Li, Chongxuan and Zhu, Jun},
  journal={Advances in neural information processing systems},
  volume={35},
  pages={5775--5787},
  year={2022}
}

@article{lu2025dpm,
  title={Dpm-solver++: Fast solver for guided sampling of diffusion probabilistic models},
  author={Lu, Cheng and Zhou, Yuhao and Bao, Fan and Chen, Jianfei and Li, Chongxuan and Zhu, Jun},
  journal={Machine Intelligence Research},
  pages={1--22},
  year={2025},
  publisher={Springer}
}

@article{yang2025fast3dcache,
  title={Fast3Dcache: Training-free 3D Geometry Synthesis Acceleration},
  author={Yang, Mengyu and Yang, Yanming and Xu, Chenyi and Song, Chenxi and Zuo, Yufan and Zhao, Tong and Li, Ruibo and Zhang, Chi},
  journal={arXiv preprint arXiv:2511.22533},
  year={2025}
}

@article{sam3d,
  title={Sam 3d: 3dfy anything in images},
  author={Chen, Xingyu and Chu, Fu-Jen and Gleize, Pierre and Liang, Kevin J and Sax, Alexander and Tang, Hao and Wang, Weiyao and Guo, Michelle and Hardin, Thibaut and Li, Xiang and others},
  journal={arXiv preprint arXiv:2511.16624},
  year={2025}
}

@inproceedings{StojanovToys4K,
  title={Using shape to categorize: Low-shot learning with an explicit shape bias},
  author={Stojanov, Stefan and Thai, Anh and Rehg, James M},
  booktitle={Proceedings of the IEEE/CVF conference on computer vision and pattern recognition},
  pages={1798--1808},
  year={2021}
}

@inproceedings{pan2023ADT,
  title={Aria digital twin: A new benchmark dataset for egocentric 3d machine perception},
  author={Pan, Xiaqing and Charron, Nicholas and Yang, Yongqian and Peters, Scott and Whelan, Thomas and Kong, Chen and Parkhi, Omkar and Newcombe, Richard and Ren, Yuheng Carl},
  booktitle={Proceedings of the IEEE/CVF International Conference on Computer Vision},
  pages={20133--20143},
  year={2023}
}

@article{ebert20253dISO,
  title={3D Arena: An Open Platform for Generative 3D Evaluation},
  author={Ebert, Dylan},
  journal={arXiv preprint arXiv:2506.18787},
  year={2025}
}

@article{zhou2023uni3d,
  title={Uni3d: Exploring unified 3d representation at scale},
  author={Zhou, Junsheng and Wang, Jinsheng and Ma, Baorui and Liu, Yu-Shen and Huang, Tiejun and Wang, Xinlong},
  journal={arXiv preprint arXiv:2310.06773},
  year={2023}
}

@inproceedings{bolya2023token,
  title={Token merging for fast stable diffusion},
  author={Bolya, Daniel and Hoffman, Judy},
  booktitle={Proceedings of the IEEE/CVF conference on computer vision and pattern recognition},
  pages={4599--4603},
  year={2023}
}

@inproceedings{feng2025quantsparse,
  title={QuantSparse: Comprehensively Compressing Video Diffusion Transformer with Model Quantization and Attention Sparsification},
  author={Feng, Weilun and Yang, Chuanguang and Qin, Haotong and Wu, Mingqiang and Li, Yuqi and Li, Xiangqi and An, Zhulin and Huang, Libo and Zhang, Yulun and Magno, Michele and others},
  booktitle={International Conference on Learning Representations (ICLR)},
  year={2026}
}

@inproceedings{zhou2018voxelnet,
  title={Voxelnet: End-to-end learning for point cloud based 3d object detection},
  author={Zhou, Yin and Tuzel, Oncel},
  booktitle={2018 IEEE/CVF Conference on Computer Vision and Pattern Recognition},
  pages={4490--4499},
  year={2018},
  organization={Ieee}
}

@inproceedings{choy20163d,
  title={3d-r2n2: A unified approach for single and multi-view 3d object reconstruction},
  author={Choy, Christopher B and Xu, Danfei and Gwak, JunYoung and Chen, Kevin and Savarese, Silvio},
  booktitle={European conference on computer vision},
  pages={628--644},
  year={2016},
  organization={Springer}
}

@inproceedings{qi2017pointnet,
  title={Pointnet: Deep learning on point sets for 3d classification and segmentation},
  author={Qi, Charles R and Su, Hao and Mo, Kaichun and Guibas, Leonidas J},
  booktitle={Proceedings of the IEEE conference on computer vision and pattern recognition},
  pages={652--660},
  year={2017}
}

@inproceedings{hong2024lrm,
  title={Lrm: Large reconstruction model for single image to 3d},
  author={Hong, Yicong and Zhang, Kai and Gu, Jiuxiang and Bi, Sai and Zhou, Yang and Liu, Difan and Liu, Feng and Sunkavalli, Kalyan and Bui, Trung and Tan, Hao},
  booktitle={International Conference on Learning Representations},
  volume={2024},
  pages={50678--50702},
  year={2024}
}

@inproceedings{park2019deepsdf,
  title={Deepsdf: Learning continuous signed distance functions for shape representation},
  author={Park, Jeong Joon and Florence, Peter and Straub, Julian and Newcombe, Richard and Lovegrove, Steven},
  booktitle={2019 IEEE/CVF conference on computer vision and pattern recognition (CVPR)},
  pages={165--174},
  year={2019},
  organization={IEEE}
}

@inproceedings{barron2021mip,
  title={Mip-nerf: A multiscale representation for anti-aliasing neural radiance fields},
  author={Barron, Jonathan T and Mildenhall, Ben and Tancik, Matthew and Hedman, Peter and Martin-Brualla, Ricardo and Srinivasan, Pratul P},
  booktitle={2021 IEEE/CVF International Conference on Computer Vision (ICCV)},
  pages={5835--5844},
  year={2021},
  organization={IEEE}
}

@inproceedings{teacache,
  title={Timestep embedding tells: It’s time to cache for video diffusion model},
  author={Liu, Feng and Zhang, Shiwei and Wang, Xiaofeng and Wei, Yujie and Qiu, Haonan and Zhao, Yuzhong and Zhang, Yingya and Ye, Qixiang and Wan, Fang},
  booktitle={2025 IEEE/CVF Conference on Computer Vision and Pattern Recognition (CVPR)},
  pages={7353--7363},
  year={2025},
  organization={IEEE}
}

@inproceedings{dicache,
  title={Dicache: Let diffusion model determine its own cache},
  author={Bu, Jiazi and Ling, Pengyang and Zhou, Yujie and Wang, Yibin and Zang, Yuhang and Lin, Dahua and Wang, Jiaqi},
  booktitle={International Conference on Learning Representations},
  volume={2026},
  pages={73778--73803},
  year={2026}
}

@inproceedings{taylorseer,
  title={From reusing to forecasting: Accelerating diffusion models with taylorseers},
  author={Liu, Jiacheng and Zou, Chang and Lyu, Yuanhuiyi and Chen, Junjie and Zhang, Linfeng},
  booktitle={2025 IEEE/CVF International Conference on Computer Vision (ICCV)},
  pages={15853--15863},
  year={2025},
  organization={IEEE}
}

@inproceedings{hicache,
  title={HiCache: A plug-in scaled-Hermite upgrade for Taylor-style cache-then-forecast diffusion acceleration},
  author={Feng, Liang and Zheng, Shikang and Liu, Jiacheng and Lin, Yuqi and Zhou, Qinming and Cai, Peiliang and Wang, Xinyu and Chen, Junjie and Zou, Chang and Ma, Yue and others},
  booktitle={International Conference on Learning Representations},
  volume={2026},
  pages={112361--112386},
  year={2026}
}

@inproceedings{speca,
  title={Speca: Accelerating diffusion transformers with speculative feature caching},
  author={Liu, Jiacheng and Zou, Chang and Lyu, Yuanhuiyi and Ren, Fei and Wang, Shaobo and Li, Kaixin and Zhang, Linfeng},
  booktitle={Proceedings of the 33rd ACM International Conference on Multimedia},
  pages={10024--10033},
  year={2025}
}

@article{zou2024duca,
  title={Accelerating diffusion transformers with dual feature caching},
  author={Zou, Chang and Zhang, Evelyn and Guo, Runlin and Xu, Haohang and He, Conghui and Hu, Xuming and Zhang, Linfeng},
  journal={arXiv preprint arXiv:2412.18911},
  year={2024}
}

@article{zou2024toca,
  title={Accelerating diffusion transformers with token-wise feature caching},
  author={Zou, Chang and Liu, Xuyang and Liu, Ting and Huang, Siteng and Zhang, Linfeng},
  journal={arXiv preprint arXiv:2410.05317},
  year={2024}
}

@article{easycache,
  title={Less is Enough: Training-Free Video Diffusion Acceleration via Runtime-Adaptive Caching},
  author={Zhou, Xin and Liang, Dingkang and Chen, Kaijin and Feng, Tianrui and Chen, Xiwu and Lin, Hongkai and Ding, Yikang and Tan, Feiyang and Zhao, Hengshuang and Bai, Xiang},
  journal={arXiv preprint arXiv:2507.02860},
  year={2025}
}

@article{bolya2022token,
  title={Token merging: Your vit but faster},
  author={Bolya, Daniel and Fu, Cheng-Yang and Dai, Xiaoliang and Zhang, Peizhao and Feichtenhofer, Christoph and Hoffman, Judy},
  journal={arXiv preprint arXiv:2210.09461},
  year={2022}
}

@article{child2019generating,
  title={Generating long sequences with sparse transformers},
  author={Child, Rewon and Gray, Scott and Radford, Alec and Sutskever, Ilya},
  journal={arXiv preprint arXiv:1904.10509},
  year={2019}
}

@article{feng2024potamoi,
  title={Potamoi: Accelerating neural rendering via a unified streaming architecture},
  author={Feng, Yu and Lin, Weikai and Liu, Zihan and Leng, Jingwen and Guo, Minyi and Zhao, Han and Hou, Xiaofeng and Zhao, Jieru and Zhu, Yuhao},
  journal={ACM Transactions on Architecture and Code Optimization},
  volume={21},
  number={4},
  pages={1--25},
  year={2024},
  publisher={ACM New York, NY}
}

@article{woollard2025instamap,
  title={InstaMap: instant-NGP for cryo-EM density maps},
  author={Woollard, Geoffrey and Zhou, Wenda and Thiede, Erik H and Lin, Chen and Grigorieff, Nikolaus and Cossio, Pilar and Dao Duc, Khanh and Hanson, Sonya M},
  journal={Biological Crystallography},
  volume={81},
  number={4},
  pages={147--169},
  year={2025},
  publisher={International Union of Crystallography}
}

@inproceedings{fridovich2022plenoxels,
  title={Plenoxels: Radiance fields without neural networks},
  author={Fridovich-Keil, Sara and Yu, Alex and Tancik, Matthew and Chen, Qinhong and Recht, Benjamin and Kanazawa, Angjoo},
  booktitle={2022 IEEE/CVF Conference on Computer Vision and Pattern Recognition (CVPR)},
  pages={5491--5500},
  year={2022},
  organization={IEEE}
}

@inproceedings{huang2025fast3d,
  title={Fast3d: Accelerating 3d multi-modal large language models for efficient 3d scene understanding},
  author={Huang, Wencan and Liu, Daizong and Hu, Wei},
  booktitle={Proceedings of the 33rd ACM International Conference on Multimedia},
  pages={10935--10944},
  year={2025}
}

@inproceedings{feng2026fast,
  title={Fast-SAM3D: 3Dfy Anything in Images but Faster},
  author={Feng, Weilun and Wu, Mingqiang and Chen, Zhiliang and Yang, Chuanguang and Qin, Haotong and Li, Yuqi and Liu, Xiaokun and Fan, Guoxin and Huang, Libo and Zhang, Yulun and An, Zhulin and Magno, Michele and Xu, Yongjun},
  booktitle={Proceedings of the International Conference on Machine Learning},
  year={2026}
}

@inproceedings{chen2025flash3d,
  title={Flash3D: Super-scaling point transformers through joint hardware-geometry locality},
  author={Chen, Liyan and Meyer, Gregory P and Zhang, Zaiwei and Wolff, Eric M and Vernaza, Paul},
  booktitle={2025 IEEE/CVF Conference on Computer Vision and Pattern Recognition (CVPR)},
  pages={6595--6604},
  year={2025},
  organization={IEEE}
}

@inproceedings{wu2024ptv3,
  title={Point transformer v3: Simpler, faster, stronger},
  author={Wu, Xiaoyang and Jiang, Li and Wang, Peng-Shuai and Liu, Zhijian and Liu, Xihui and Qiao, Yu and Ouyang, Wanli and He, Tong and Zhao, Hengshuang},
  booktitle={2024 IEEE/CVF Conference on Computer Vision and Pattern Recognition (CVPR)},
  pages={4840--4851},
  year={2024},
  organization={IEEE}
}

@article{mvsam3d,
  title={Mv-sam3d: Adaptive multi-view fusion for layout-aware 3d generation},
  author={Li, Baicheng and Wu, Dong and Li, Jun and Zhou, Shunkai and Zeng, Zecui and Li, Lusong and Zha, Hongbin},
  journal={arXiv preprint arXiv:2603.11633},
  year={2026}
}

@book{morton1966computer,
  title={A computer oriented geodetic data base and a new technique in file sequencing},
  author={Morton, Guy M},
  year={1966},
  publisher={International Business Machines Company}
}

@article{zhang2025fastSTA,
  title={Fast video generation with sliding tile attention},
  author={Zhang, Peiyuan and Chen, Yongqi and Su, Runlong and Ding, Hangliang and Stoica, Ion and Liu, Zhengzhong and Zhang, Hao},
  journal={arXiv preprint arXiv:2502.04507},
  year={2025}
}

@article{wu2026echo,
  title={Echo-Forcing: A Scene Memory Framework for Interactive Long Video Generation},
  author={Wu, Mingqiang and Feng, Weilun and Zhang, Zhefeng and Qin, Haotong and Li, Yuqi and Fan, Guoxin and Liu, Xiaokun and An, Zhulin and Huang, Libo and Xu, Yongjun and others},
  journal={arXiv preprint arXiv:2605.16003},
  year={2026}
}

@article{chung2026seacache,
  title={SeaCache: Spectral-Evolution-Aware Cache for Accelerating Diffusion Models},
  author={Chung, Jiwoo and Hyun, Sangeek and Lee, MinKyu and Han, Byeongju and Cha, Geonho and Wee, Dongyoon and Hong, Youngjun and Heo, Jae-Pil},
  journal={arXiv preprint arXiv:2602.18993},
  year={2026}
}

@article{vaswani2017attention,
  title={Attention is all you need},
  author={Vaswani, Ashish and Shazeer, Noam and Parmar, Niki and Uszkoreit, Jakob and Jones, Llion and Gomez, Aidan N and Kaiser, {\L}ukasz and Polosukhin, Illia},
  journal={Advances in neural information processing systems},
  volume={30},
  year={2017}
}

@inproceedings{ren2026fastgs,
  title={Fastgs: Training 3d gaussian splatting in 100 seconds},
  author={Ren, Shiwei and Wen, Tianci and Fang, Yongchun and Lu, Biao},
  booktitle={Proceedings of the IEEE/CVF Conference on Computer Vision and Pattern Recognition},
  pages={26094--26103},
  year={2026}
}

@inproceedings{chen2025dashgaussian,
  title={Dashgaussian: Optimizing 3d gaussian splatting in 200 seconds},
  author={Chen, Youyu and Jiang, Junjun and Jiang, Kui and Tang, Xiao and Li, Zhihao and Liu, Xianming and Nie, Yinyu},
  booktitle={2025 IEEE/CVF Conference on Computer Vision and Pattern Recognition (CVPR)},
  pages={11146--11155},
  year={2025},
  organization={IEEE}
}

@inproceedings{burley2012physically,
  title={Physically-based shading at disney},
  author={Burley, Brent and Studios, Walt Disney Animation},
  booktitle={Acm siggraph},
  volume={2012},
  number={2012},
  pages={1--7},
  year={2012},
  organization={vol. 2012}
}

@article{schaul2015prioritized,
  title={Prioritized experience replay},
  author={Schaul, Tom and Quan, John and Antonoglou, Ioannis and Silver, David},
  journal={arXiv preprint arXiv:1511.05952},
  year={2015}
}

@inproceedings{baker2014adaptive,
  title={Adaptive selection methods for genetic algorithms},
  author={Baker, James Edward},
  booktitle={Proceedings of the first international conference on genetic algorithms and their applications},
  pages={101--106},
  year={2014},
  organization={Psychology Press}
}

@article{roy2021efficient,
  title={Efficient content-based sparse attention with routing transformers},
  author={Roy, Aurko and Saffar, Mohammad and Vaswani, Ashish and Grangier, David},
  journal={Transactions of the Association for Computational Linguistics},
  volume={9},
  pages={53--68},
  year={2021},
  publisher={MIT Press One Rogers Street, Cambridge, MA 02142-1209, USA journals-info~…}
}

@ARTICLE{dynamicvit,
  author={Rao, Yongming and Liu, Zuyan and Zhao, Wenliang and Zhou, Jie and Lu, Jiwen},
  journal={IEEE Transactions on Pattern Analysis and Machine Intelligence}, 
  title={Dynamic Spatial Sparsification for Efficient Vision Transformers and Convolutional Neural Networks}, 
  year={2023},
  volume={45},
  number={9},
  pages={10883-10897},
  doi={10.1109/TPAMI.2023.3263826}}

@article{feng2026mpq,
  title={Mpq-dmv2: Flexible residual mixed precision quantization for low-bit diffusion models with temporal distillation},
  author={Feng, Weilun and Yang, Chuanguang and Qin, Haotong and Li, Yuqi and Li, Xiangqi and An, Zhulin and Huang, Libo and Diao, Boyu and Zhuang, Fuzhen and Magno, Michele and others},
  journal={IEEE Transactions on Pattern Analysis and Machine Intelligence},
  year={2026},
  publisher={IEEE}
}

@ARTICLE{3dsurvey,
  author={Guo, Yulan and Wang, Hanyun and Hu, Qingyong and Liu, Hao and Liu, Li and Bennamoun, Mohammed},
  journal={IEEE Transactions on Pattern Analysis and Machine Intelligence}, 
  title={Deep Learning for 3D Point Clouds: A Survey}, 
  year={2021},
  volume={43},
  number={12},
  pages={4338-4364},
  doi={10.1109/TPAMI.2020.3005434}}

@ARTICLE{Benchmark,
  author={Sulzer, Raphael and Marlet, Renaud and Vallet, Bruno and Landrieu, Loic},
  journal={IEEE Transactions on Pattern Analysis and Machine Intelligence}, 
  title={A Survey and Benchmark of Automatic Surface Reconstruction From Point Clouds}, 
  year={2025},
  volume={47},
  number={3},
  pages={2000-2019},
  doi={10.1109/TPAMI.2024.3510932}}
\bibliographystyle{IEEEtran}

\section{biography section}

\begin{IEEEbiography}
[{\includegraphics[width=1in,height=1.25in,
clip,keepaspectratio]{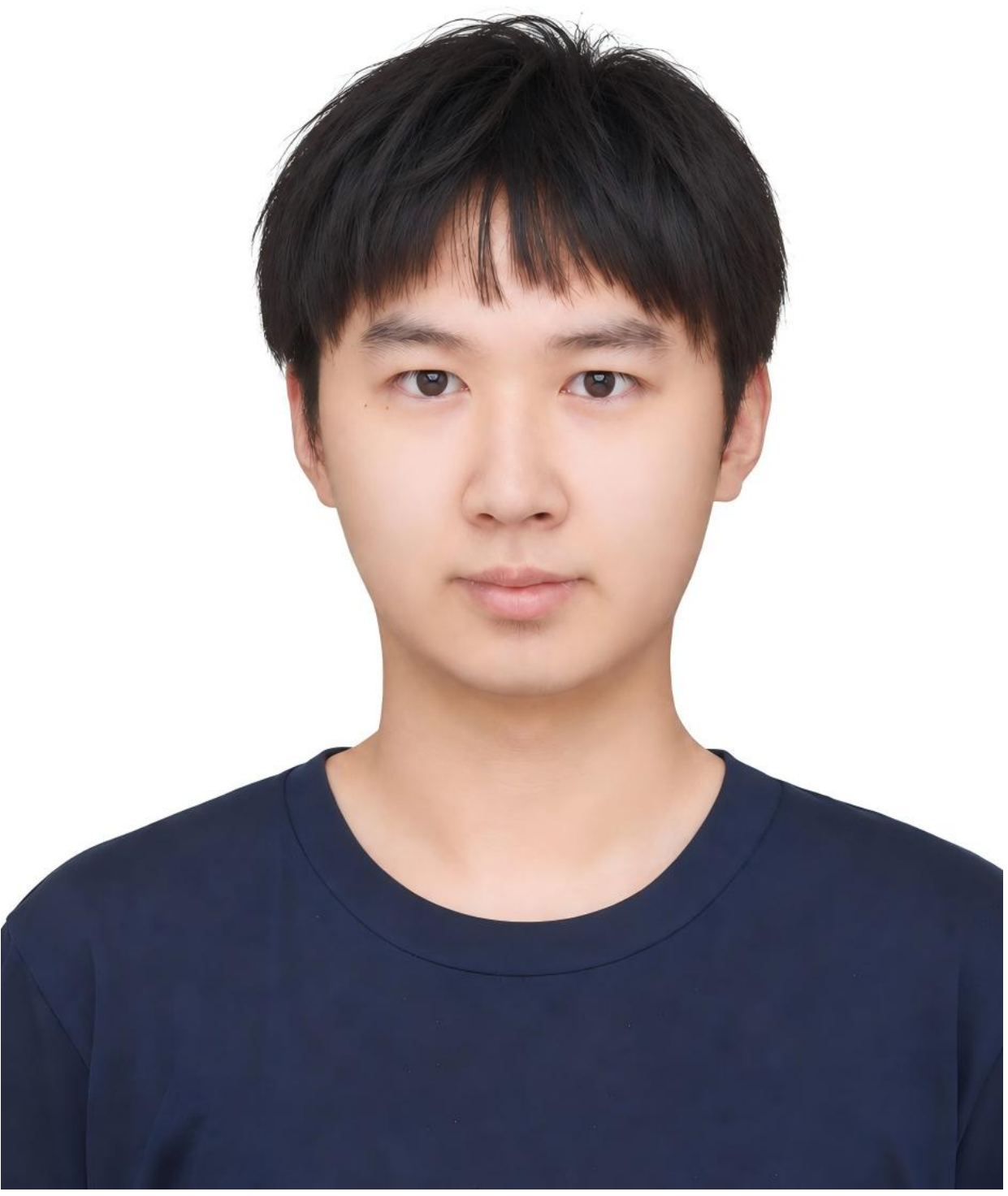}}]
{Mingqiang Wu}
Mingqiang Wu received the B.E. degree from China University
of Mining and Technology (Beijing), in 2025. He is currently
working toward the master's degree at the State Key Laboratory of AI Safety, Institute of
Computing Technology, Chinese Academy of Sciences, China.
He has published papers at prestigious peer-reviewed
conferences, including ICLR and ICML. His research interests
include efficient visual generation, model compression,
and world models.
\end{IEEEbiography}

\begin{IEEEbiography}
[{\includegraphics[width=1in,height=1.25in,
clip,keepaspectratio]{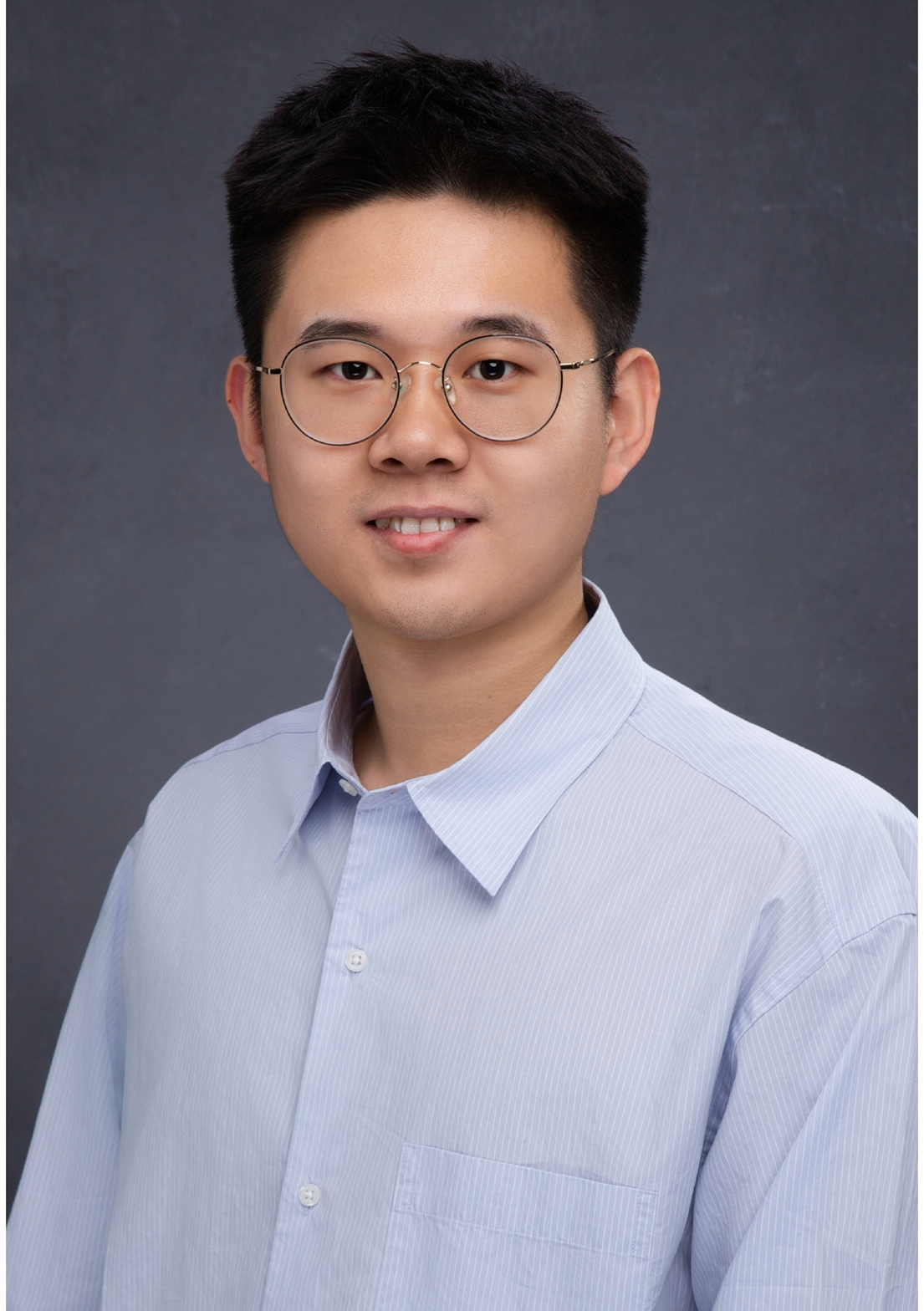}}]
{Chuanguang Yang}
Chuanguang Yang received the B.E. degree from the Shandong Normal University, Jinan, China, in 2018, and the Ph.D. degree from the Institute of Computing Technology, Chinese Academy of Sciences, Beijing, China, in 2023. He is currently an Associate Professor at the Institute of Computing Technology, Chinese Academy of Sciences, Beijing, China. He was a recipient of the CCF Doctoral Dissertation Award Nomination in 2024. His research interests include knowledge distillation, model compression, and computer vision.
\end{IEEEbiography}

\begin{IEEEbiography}
[{\includegraphics[width=1in,height=1.25in,
clip,keepaspectratio]{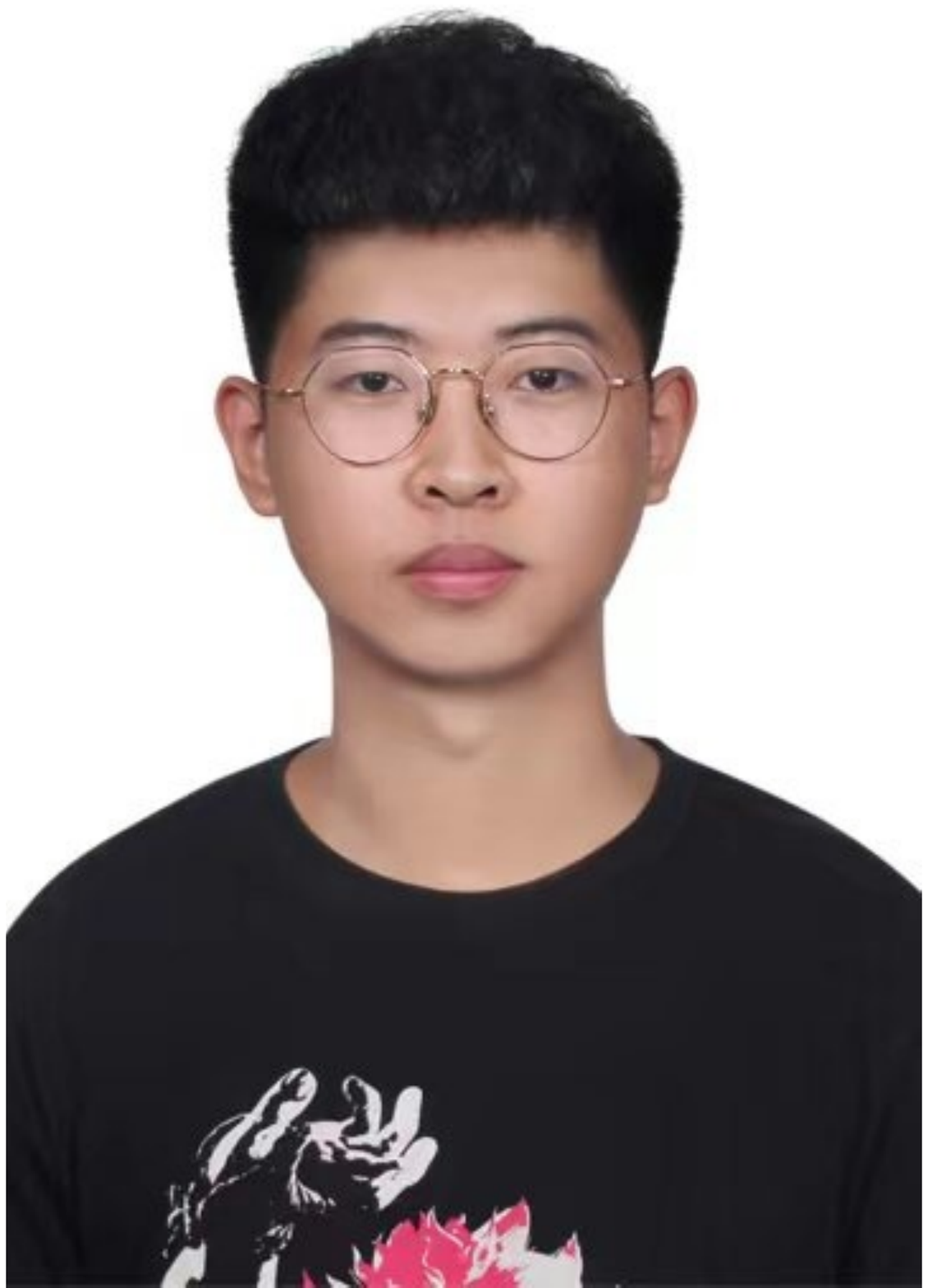}}]
{Weilun Feng}
Weilun Feng received the B.E. degree from Beihang University, Beijing, China, in 2024. He is currently working toward the doctoral degree with the Institute of Computing Technology, Chinese Academy of Sciences, China. He has published papers on some prestigious refereed conferences such as ICML, CVPR, and AAAI etc. His research interests include model quantization, knowledge distillation, and visual generation.
\end{IEEEbiography}

\begin{IEEEbiography}
[{\includegraphics[width=1in,height=1.25in,
clip,keepaspectratio]{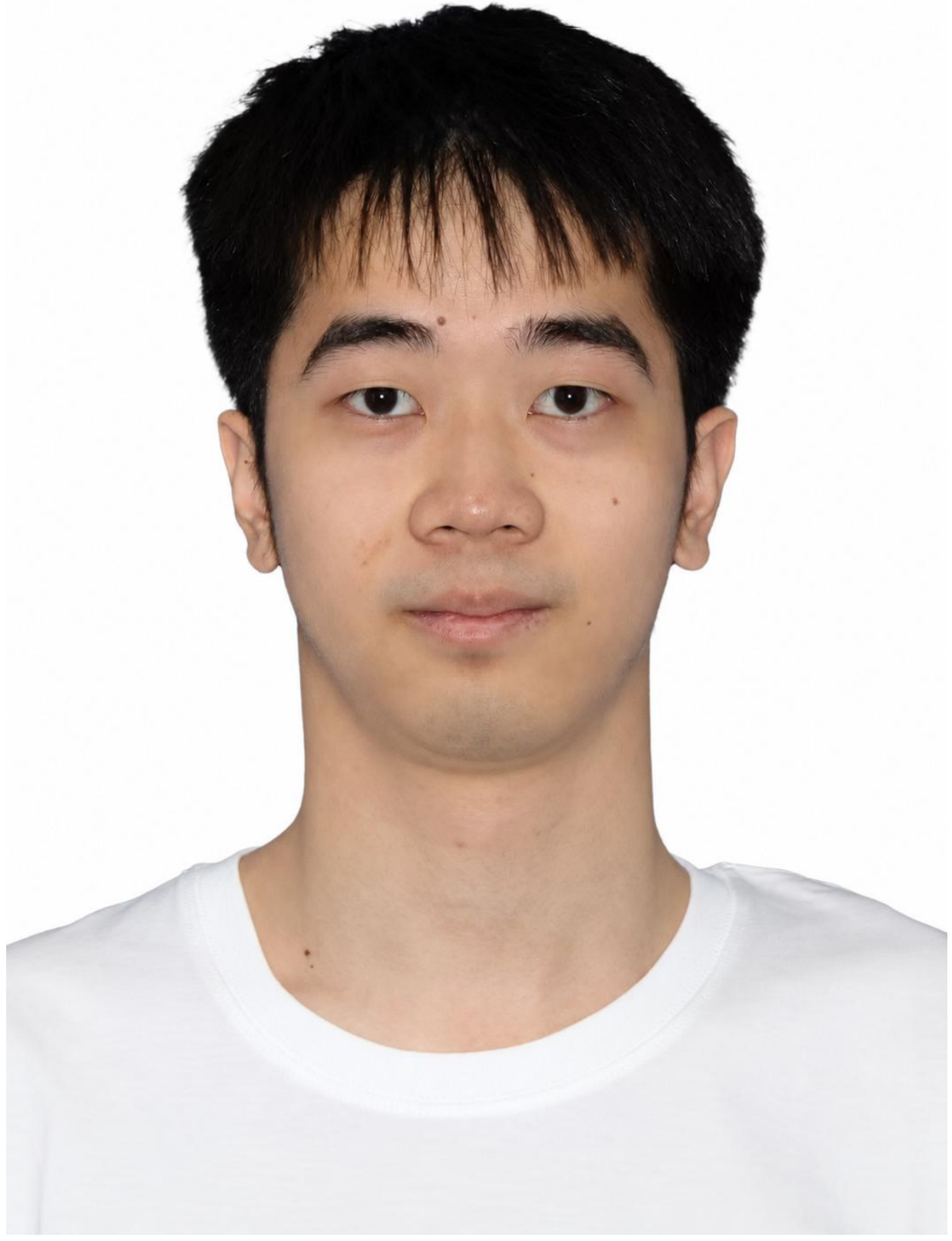}}]
{Zhiliang Chen}
Zhiliang Chen received the B.E. degree from China University
of Mining and Technology (Beijing), in 2026.
\end{IEEEbiography}

\begin{IEEEbiography}
[{\includegraphics[width=1in,height=1.25in,
clip,keepaspectratio]{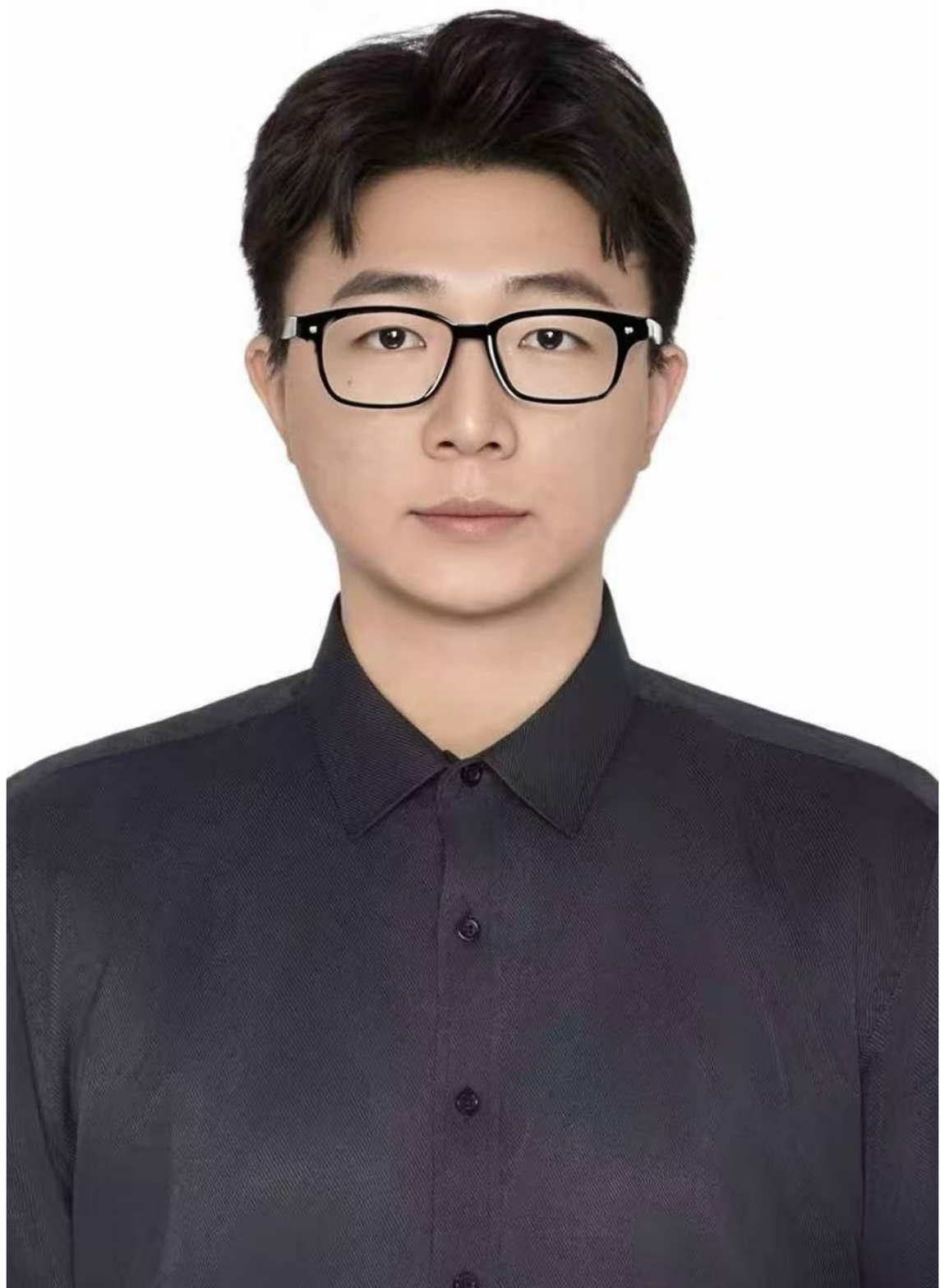}}]
{Yuqi Li}
Yuqi Li is currently with the City College of New York, City University of New York. He graduated with a Bachelor’s degree from Southwest University in 2023. His research interests lie in the field of computer vision and multimodal learning.
\end{IEEEbiography}

\begin{IEEEbiography}
[{\includegraphics[width=1in,height=1.25in,
clip,keepaspectratio]{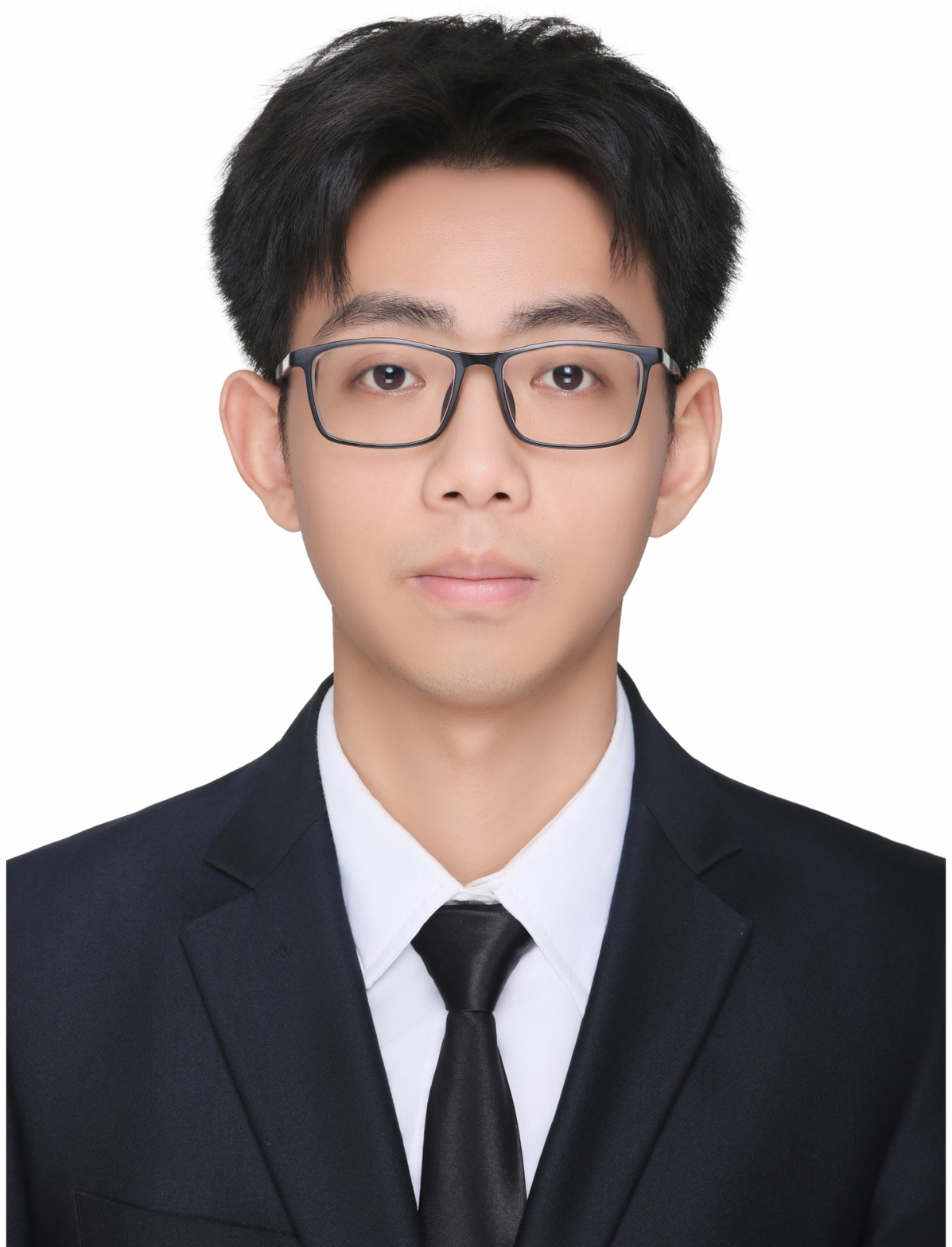}}]
{Guoxin Fan}
Guoxin Fan received the B.E. degree from Fuzhou University, Fuzhou, China, in 2026. He is currently pursuing the M.S. degree at the Institute of Computing Technology, Chinese Academy of Sciences, China. His research interests include acceleration of world models and visual generation.
\end{IEEEbiography}

\begin{IEEEbiography}
[{\includegraphics[width=1in,height=1.25in,
clip,keepaspectratio]{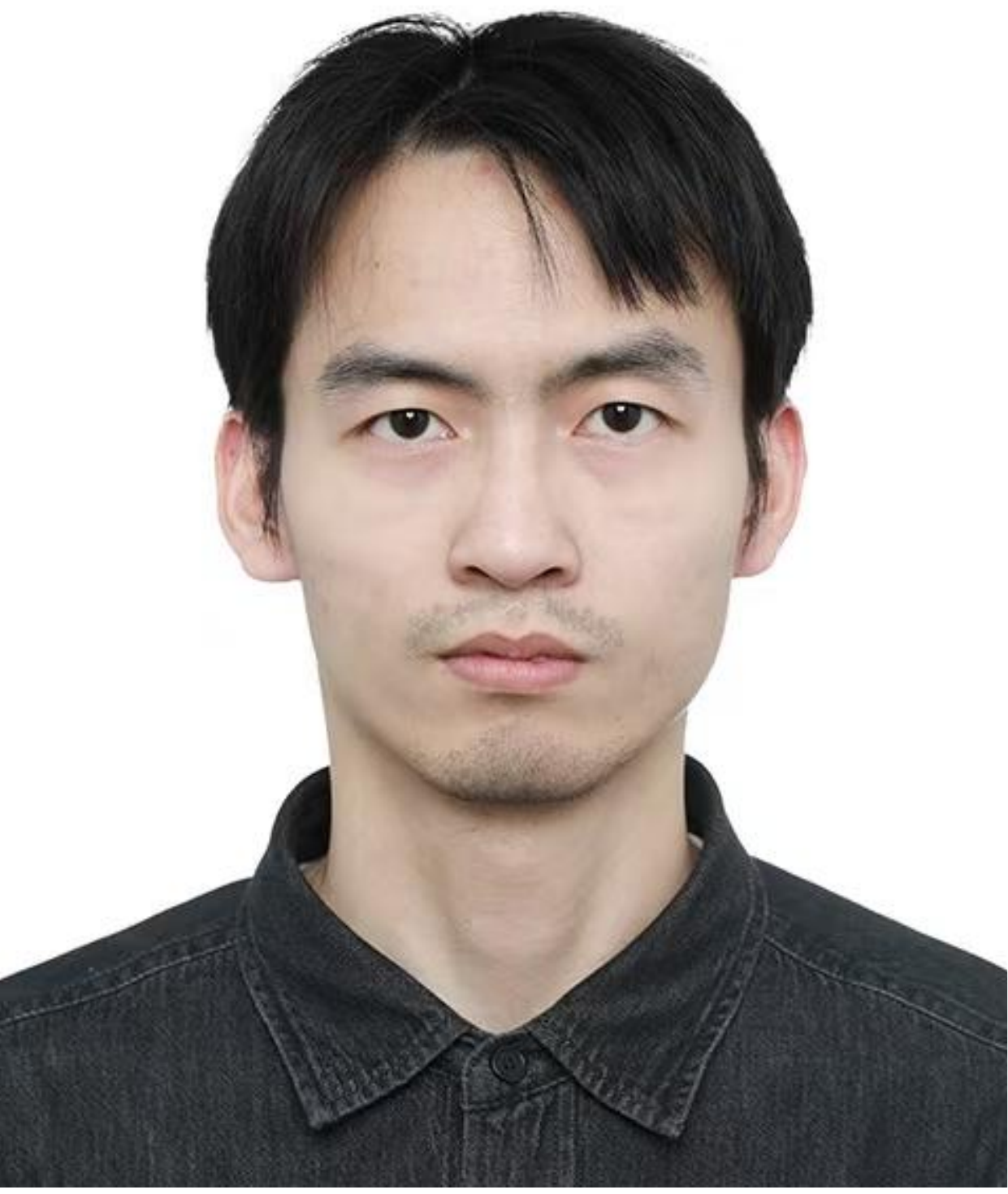}}]
{Jitao Lu}
Jitao Lu received the B.E. degree from Huazhong University of Science and Technology, Wuhan, China, in 2026. He is currently working toward the Master degree with the Institute of Computing Technology, Chinese Academy of Sciences, China.
\end{IEEEbiography}

\begin{IEEEbiography}
[{\includegraphics[width=1in,height=1.25in,
clip,keepaspectratio]{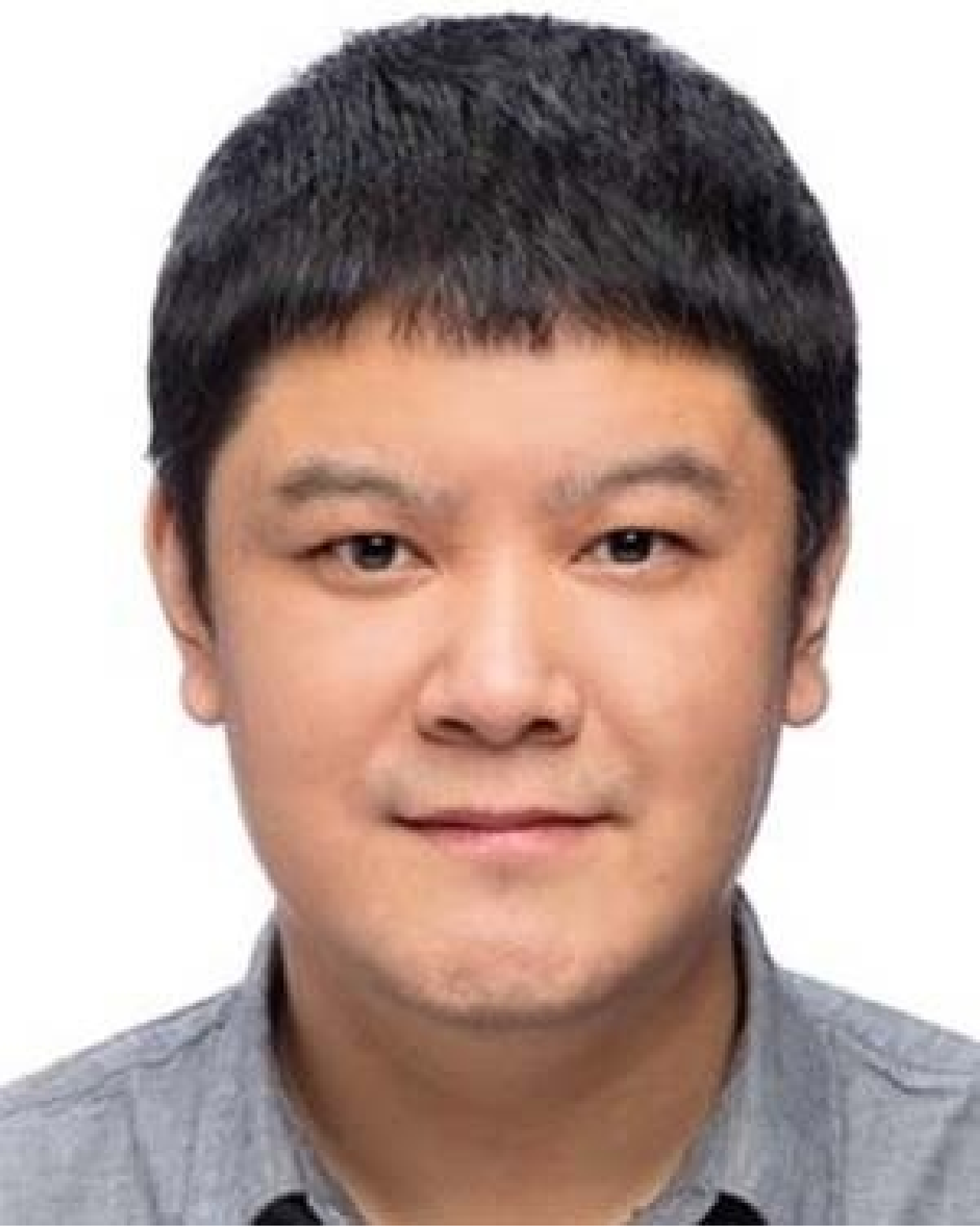}}]
{Zhulin An}
Zhulin An received B.Eng. and M.Eng. degrees in Computer Science from Hefei University of Technology, Hefei, China, in 2003 and 2006, respectively, and a Ph.D. degree in Computer Communication from the Chinese Academy of Sciences, Beijing, China, in 2010. He is currently an associate researcher at the Institute of Computing Technology, Chinese Academy of Sciences, Beijing, China. His research interests include the optimization of deep neural networks and lifelong learning.
\end{IEEEbiography}

\begin{IEEEbiography}
[{\includegraphics[width=1in,height=1.25in,
clip,keepaspectratio]{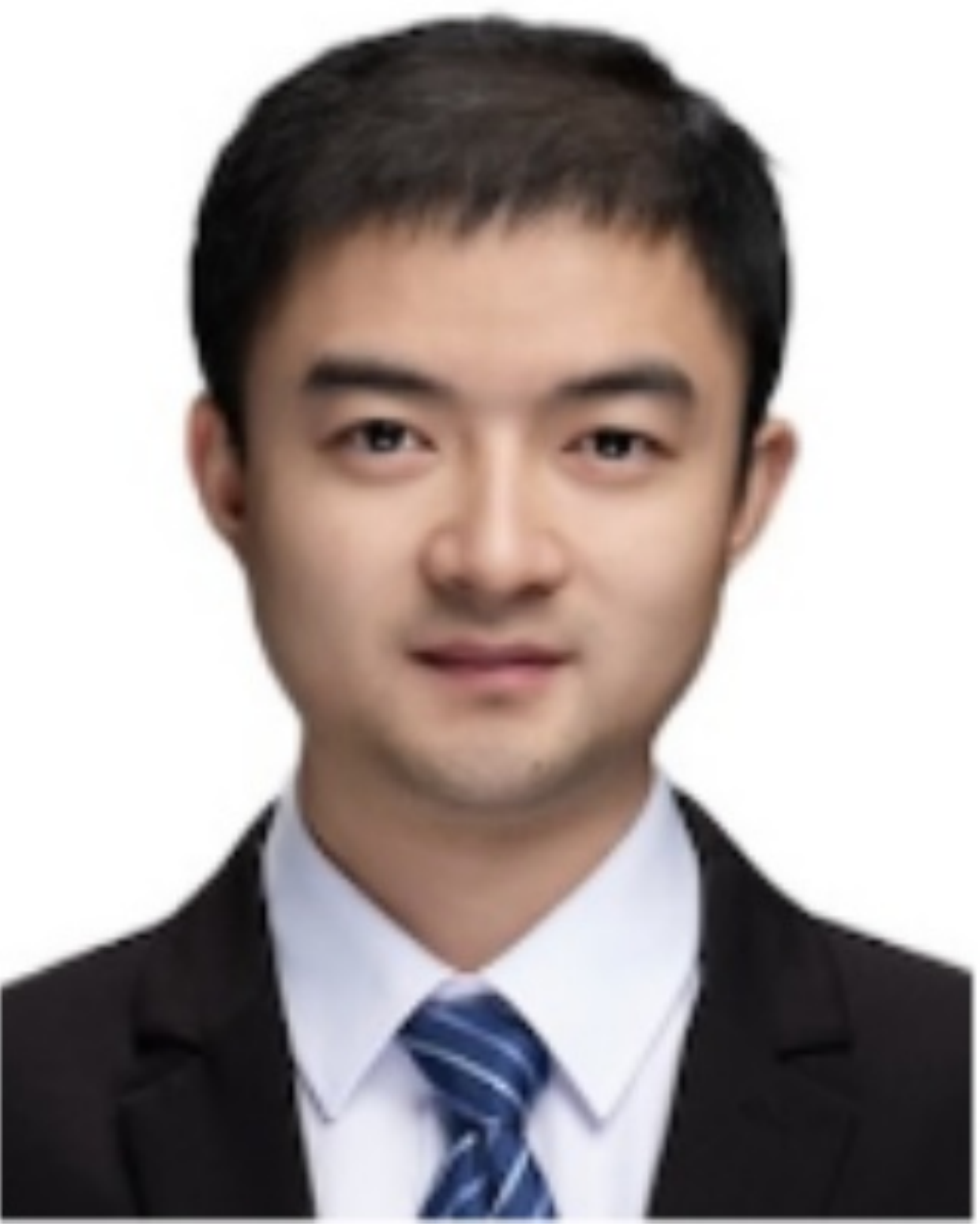}}]
{Libo Huang}
Libo Huang received a B.S. degree in Mathematics from Jiangxi Normal University, Jiangxi, China, in 2016, and a Ph.D. degree in Information Engineering from the Guangdong University of Technology, Guangdong, China, in 2021. He was a joint Ph.D. student at Brunel University, London, UK, from 2019 to 2020. He is currently an assistant researcher at the Institute of Computing Technology, Chinese Academy of Sciences, Beijing, China. His research interests include machine learning theories and deep learning applications.
\end{IEEEbiography}

\begin{IEEEbiography}
[{\includegraphics[width=1in,height=1.25in,
clip,keepaspectratio]{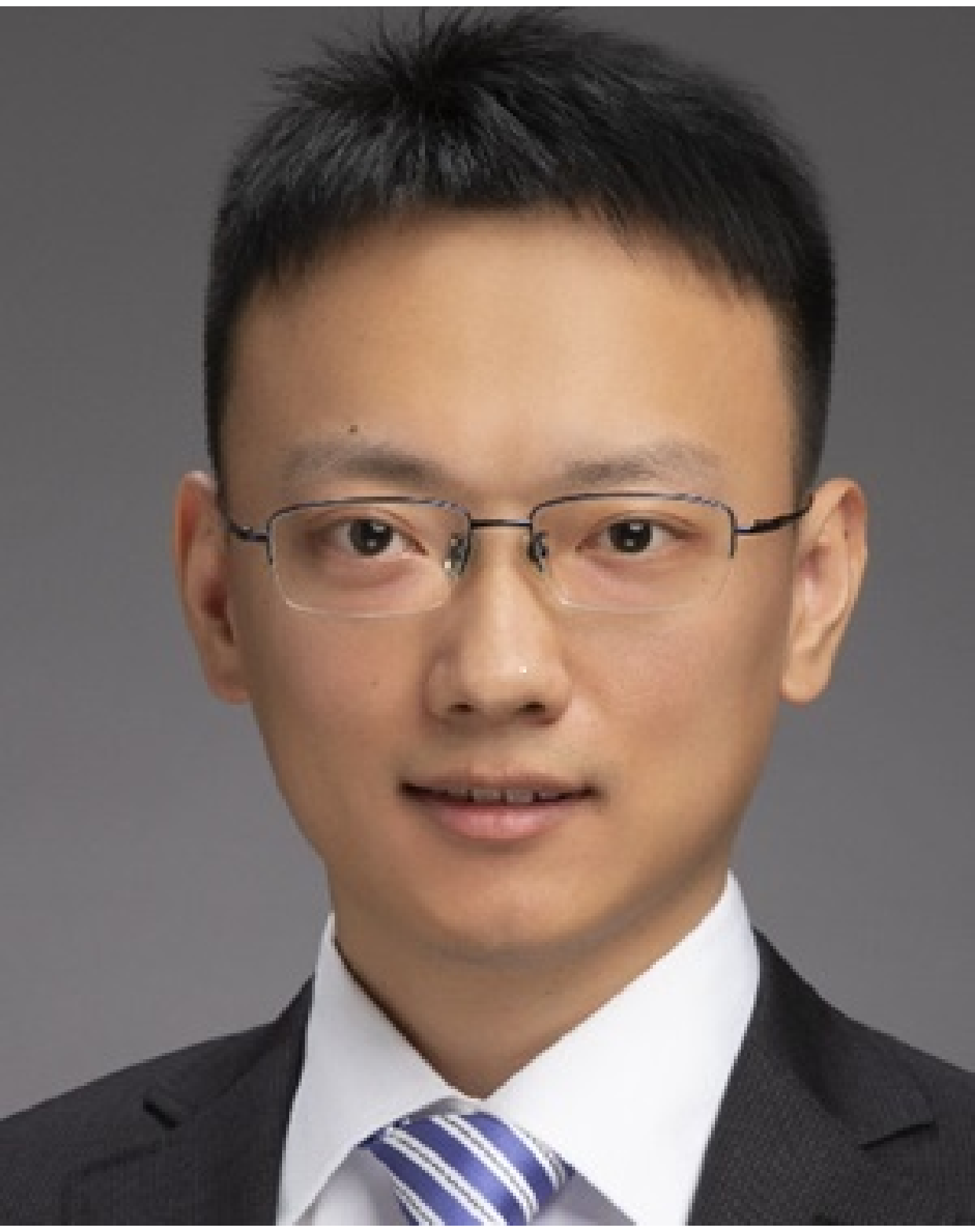}}]
{Boyu Diao}
Boyu Diao is an Associate Professor at the Institute of Computing Technology, Chinese Academy of Sciences; He received his Ph.D. in Computer Architecture from ICT CAS in 2018 and his B.Eng. in Computer Science from Beijing Institute of Technology in 2012. He leads a group towards Efficient Machine Learning for Edge Intelligence Systems with main research interests in Algorithm and Hardware CoDesign for Efficient Deep Learning; Deep Learning Compilers; and On-device Learning Systems.
\end{IEEEbiography}

\begin{IEEEbiography}[{\includegraphics[width=1in,height=1.25in,clip,keepaspectratio]{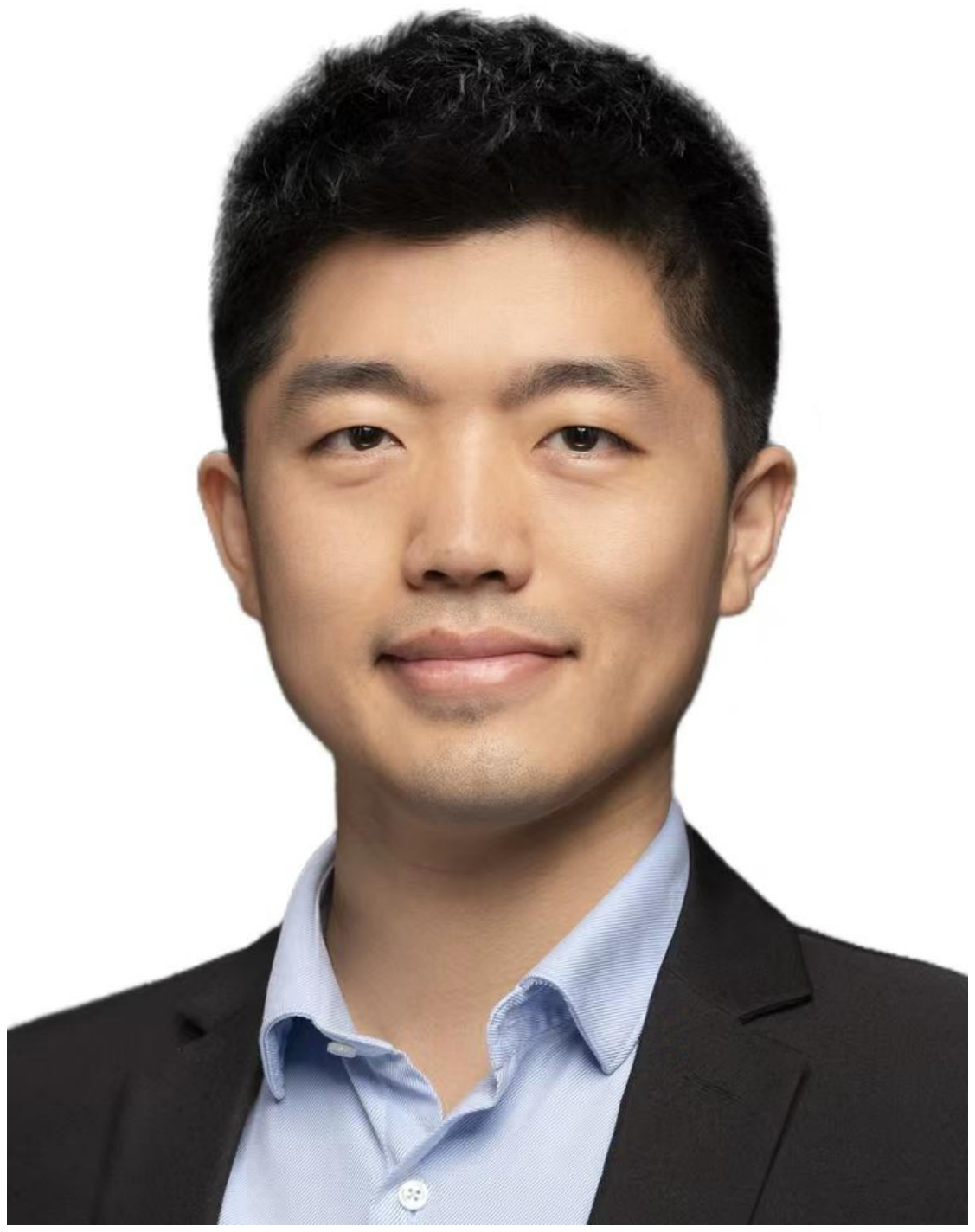}}]
{Fei Wang} received the PhD degree in computer architecture from the Institute of Computing Technology, Chinese Academy of Sciences, in 2017. From 2017 to 2020, he was a research assistant with the Institute of Computing Technology, Chinese Academy of Sciences. From 2020 to 2025, he was an associate professor with the Institute of Computing Technology, Chinese Academy of Sciences. Since 2025, he has been working as a Professor at the State Key Laboratory of AI Safety, Institute of Computing Technology, Chinese Academy of Sciences, Beijing, China. His main research interest includes spatiotemporal data mining, time series analysis and AI for science.
\end{IEEEbiography}

\begin{IEEEbiography}
[{\includegraphics[width=1in,height=1.25in,clip,keepaspectratio]{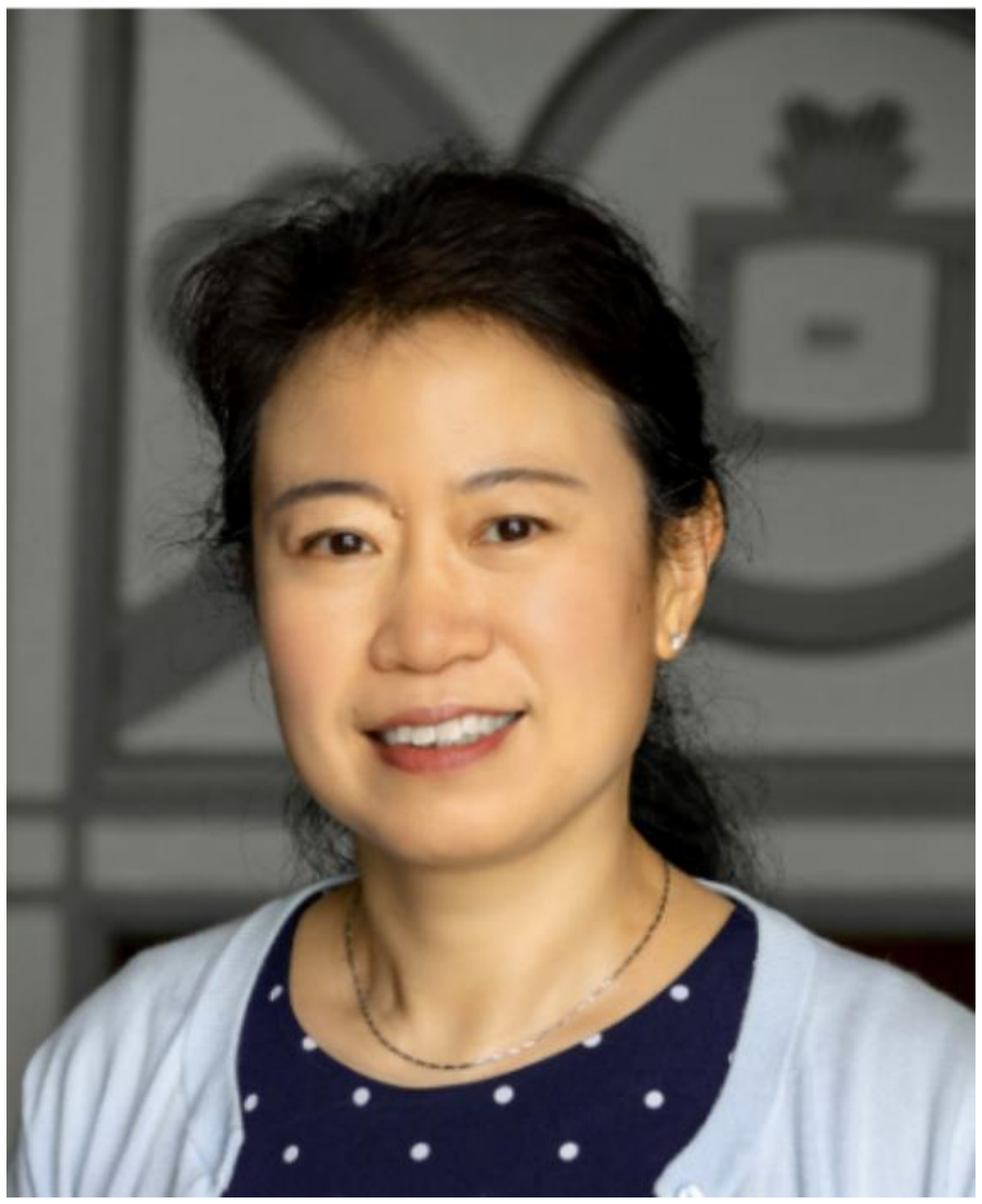}}]
{Yingli Tian}
(Fellow, IEEE) received the BS and MS degrees from Tianjin University, China, in 1987 and 1990, and the PhD degree from the Chinese University of Hong Kong, Hong Kong, in 1996. After holding a faculty position with the National Laboratory of Pattern Recognition, Chinese Academy of Sciences, Beijing, she joined Carnegie Mellon University, in 1998, where she was a postdoctoral fellow with the Robotics Institute. She then worked as a research staff member with IBM T. J. Watson Research Center from 2001 to 2008. She is one of the inventors of the IBM Smart Surveillance Solutions. Currently, she is a CUNY distinguished professor with the Department of Electrical Engineering, City College and the Department of Computer Science, Graduate Center, the City University of New York. Her research focuses on a wide range of computer vision problems from scene understanding, medical imaging analysis, human behavior analysis, to facial expression recognition and assistive technology. She is a fellow of the IAPR.
\end{IEEEbiography}

\begin{IEEEbiography}
[{\includegraphics[width=1in,height=1.25in,
clip,keepaspectratio]{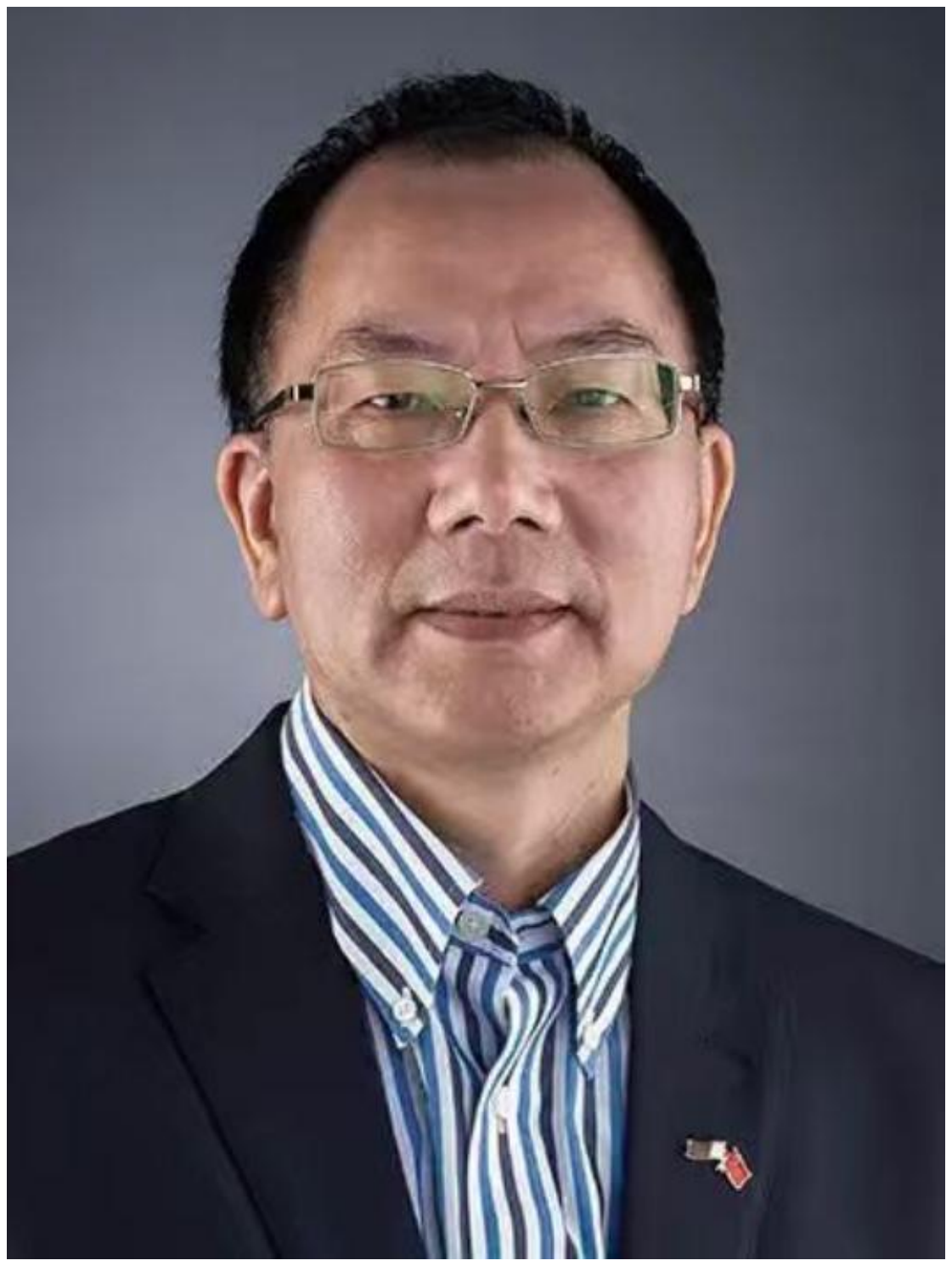}}]
{Tingwen Huang}
Tingwen Huang (Fellow, IEEE) received the B.S. degree in mathematics from Southwest University, Chongqing, China, in 1990, the M.S. degree in applied mathematics from Sichuan University, Chengdu, China, in 1993, and the Ph.D. degree in applied mathematics from Texas A\&M University at College Station, College Station, TX, USA, in 2002.  
Following his graduation, he worked as a Visiting Assistant Professor with Texas A\&M University at College Station. Then, he joined Texas A\&M University at Qatar, Doha, Qatar, as an Assistant Professor in August 2003, then he was promoted to Professor in 2013. His focus areas for research interests include computational intelligence, smart and dynamic systems, optimization and control, and cybersecurity.
\end{IEEEbiography}

\begin{IEEEbiography}
[{\includegraphics[width=1in,height=1.25in,
clip,keepaspectratio]{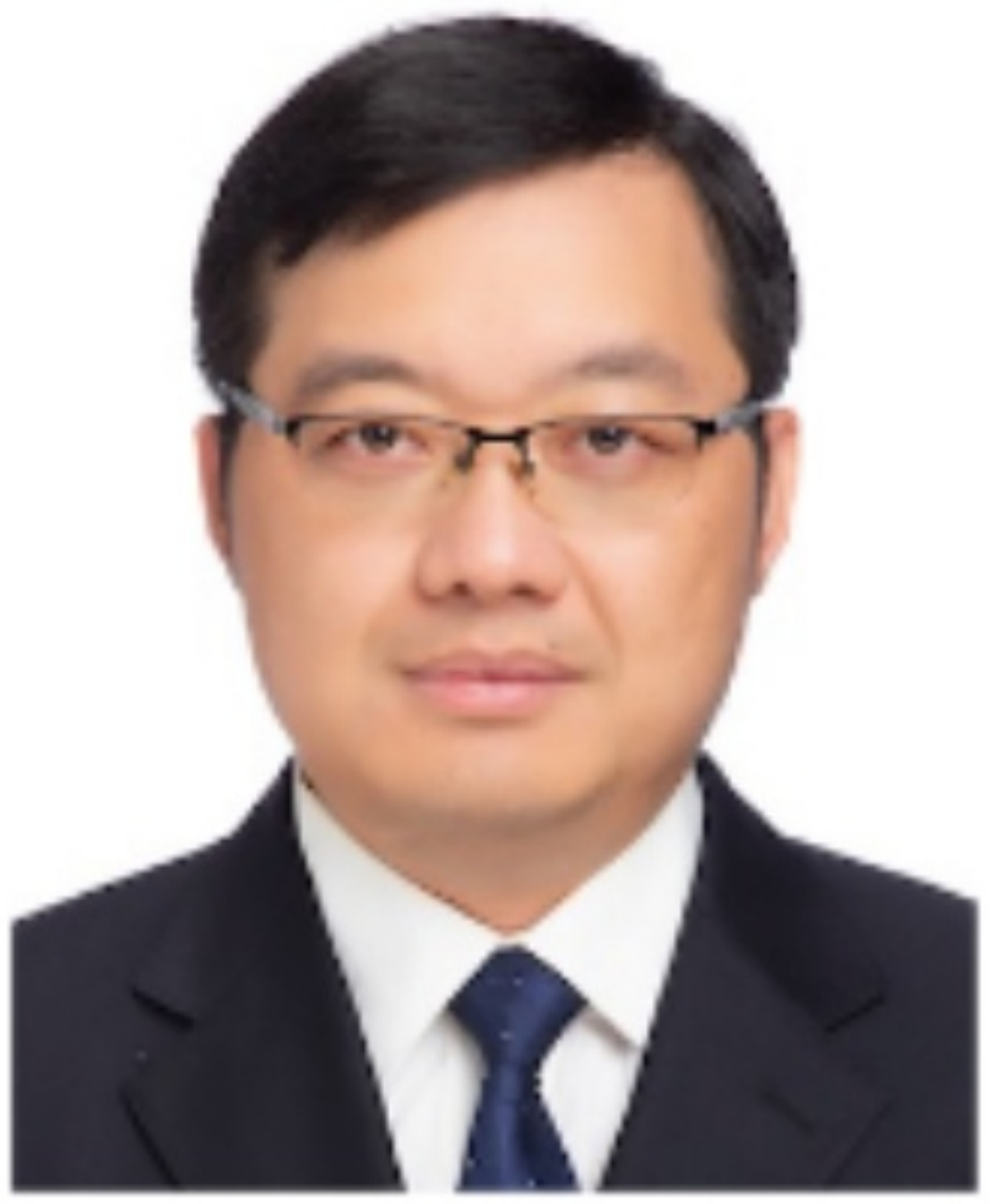}}]
{Yongjun Xu}
Yongjun Xu received a B.Eng. degree in Computer Communication from the Xi’an Institute of Posts and Telecoms, Xi’an, China, in 2001, and a Ph.D. degree in Computer Communication from the Institute of Computing Technology, Chinese Academy of Sciences, Beijing, China, in 2006. He is currently a researcher at the Institute of Computing Technology, Chinese Academy of Sciences, Beijing, China. His research interests include artificial intelligence systems and big data processing.
\end{IEEEbiography}

\end{document}